\documentclass[10pt]{article}
\usepackage[preprint]{tmlr}
\usepackage[utf8]{inputenc}
\usepackage[T1]{fontenc}
\usepackage{hyperref}
\usepackage{url}
\let\cite\citep
\usepackage{microtype}
\usepackage{graphicx}
\usepackage{caption}
\usepackage{booktabs}
\usepackage{multirow}
\usepackage{longtable}
\usepackage{nicefrac}
\usepackage{xcolor}
\usepackage{amsmath}
\usepackage{amssymb}
\usepackage{mathtools}
\usepackage{amsthm}
\usepackage{enumitem}
\usepackage{placeins}
\usepackage[capitalize,noabbrev]{cleveref}

\newcommand{\compactsubsection}[2]{\subsection{#1.}\label{#2}}

\theoremstyle{plain}

\theoremstyle{definition}

\theoremstyle{remark}

\usepackage{float}
\hypersetup{hidelinks}
\title{Weight-Space 3D Object Localization\\on Real-World NeRFs}
\author{\name Azeez Abdikarim\qquad Simon Matern\qquad Olaf Hellwich\\
\addr Technische Universität Berlin}
\hypersetup{pdftitle={Weight-Space 3D Object Localization on Real-World NeRFs}, pdfauthor={Azeez Abdikarim, Simon Matern, Olaf Hellwich}}

\begin{document}

\maketitle

\begin{abstract}
We extend weight-space learning to 3D object localization in real-world scenes. We focus on a triplane-based NeRF (Tri-MipRF) because it trains quickly, reconstructs scenes with high quality, and stores axis-aligned feature planes (mipmaps) that preserve spatial locality. Adapted image-based encoders can use these mipmaps to predict 3D bounding boxes directly from the weights of the implicit neural representation. To study this at scale, we fit 12,491 Tri-MipRF models to real-world Objectron scenes. Our best supervised weight-space reader encodes each feature plane with a separate ImageNet-initialized ResNet-50, concatenates the three embeddings with a class ``query'', and predicts the box with a single head. Across three seeds it reaches $0.301\pm0.002$ mean 3D IoU on 2,514 test scenes, with 60.2\% of predictions above 0.25 IoU and 14.4\% above 0.50. We compare this direct readout with two ways of using the fitted field itself. Render-and-detect runs MediaPipe, the image-based 3D detector released with Objectron, on 2 to 32 rendered views. On the 1,288 test scenes in the four supported categories, our reader takes 11.5\,ms per scene. At four views, render-and-detect achieves higher mean 3D IoU (0.351 versus 0.301) but takes 450\,ms, 39 times as long as reading the planes. At 32 views it takes about 3\,s. At every view budget we test, our reader places more boxes above 0.25 IoU than render-and-detect, though fewer above 0.50. Query-and-detect instead samples the field's density on a dense grid and trains a PointNet to localize the object from those points. Our reader is more accurate than this PointNet baseline on every accuracy measure we report, and it runs at a similar speed. The field's MLP weights also support localization, although adding an MLP reader to a shared plane encoder yields little change in mean IoU. These results quantify the tradeoff between fast localization from stored feature planes and tighter boxes from rendered views.
\end{abstract}
\section{Introduction}
\label{sec:intro}

Building systems that interact in the physical world hinges on reliable 3D understanding, which is fundamentally dependent on the representation that we have of the scene. Typically, we have observations of a scene in the form of images, videos, depth or even LiDAR, which can be used  to create explicit 3D maps such as point clouds, voxel grids, and meshes. While these representations have proven effective on a number of 3D tasks such as 3D-based medical diagnostics, navigation, and asset generation, their explicit nature ties their data footprint to the level of detail they need to express. This footprint is the number of elements a representation stores, such as pixels, points or voxels, and it grows with resolution at a rate that depends on what is sampled. Image collections grow linearly with the number of views. Meshes and point clouds cover surfaces and grow quadratically with linear resolution. Dense voxel grids fill the volume and grow cubically.

In contrast to explicit methods, Implicit Neural Representations (INRs) can encode signals like images, audio, and 3D scenes as continuous functions parameterized by neural network weights $\theta$~\cite{mildenhall2020nerfrepresentingscenesneural,chibane2020neuralunsigneddistancefields}. By normalizing a scene's coordinates, we can represent scenes of vastly different physical scales with a fixed number of parameters. Given that the INR is a continuous function, we can then query it, and render samples from it, at arbitrary resolutions. These attractive properties motivate us to investigate whether we can operate directly on these learned scene representations for spatial reasoning tasks.

Neural Radiance Fields (NeRFs) are particularly compelling INRs for this investigation. After training on a set of posed images, a NeRF can be used to synthesize images from novel viewpoints in the scene, through volume rendering. Since we can reconstruct arbitrary views of the scene from the same set of parameters $\theta$, we can think of $\theta$ as a code that represents the underlying 3D 'signal' of the scene as a whole.

\begin{figure}[!b]
  \centering
  \includegraphics[width=\linewidth]{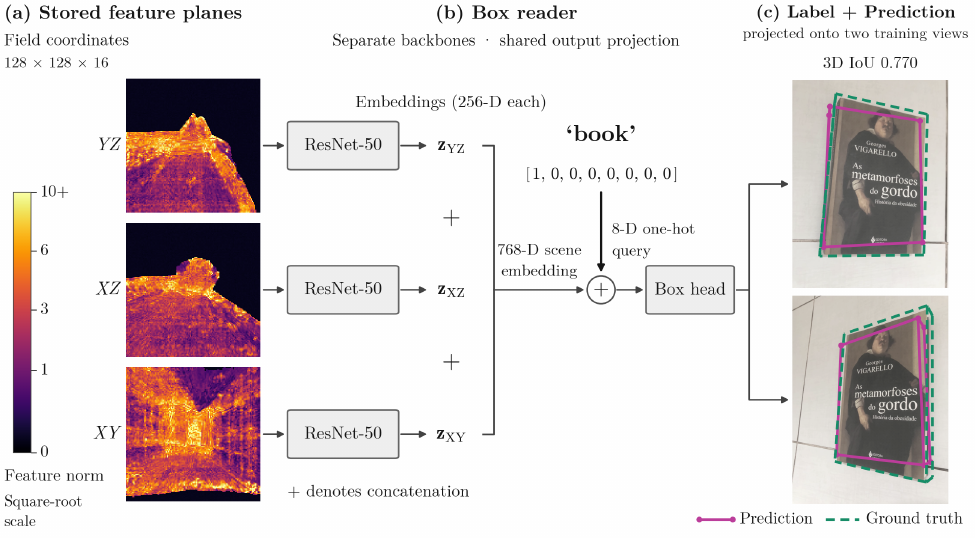}
  \caption{\textbf{Reading a 3D box from a fitted scene.}
  Each ResNet-50 encodes one 16-channel plane, shown here by its feature norm.
  The box head receives a 776-dimensional vector formed by concatenating the
  768-dimensional scene embedding with the eight-dimensional category query.
  Two photographs used to fit the NeRF show the predicted box (solid magenta)
  and its annotation (dashed green). This is the best-matching book for this
  reader at seed 42, with the highest 3D IoU (0.770) among the 346 book
  scenes in the official test split. Appendix Figure~\ref{fig:sample_prediction} shows predictions nearest the median.}
  \label{fig:book_readout}
\end{figure}

This raises an interesting question from the perspective of information theory. If a NeRF's parameters $\theta$ already encode 3D structure sufficiently to enable novel view synthesis, can we decode an object's position, size and orientation directly from $\theta$, bypassing the rendering process entirely?

Given a trained NeRF, the straightforward approach to 3D localization would be to render views and apply image-based methods. One could also query the function densely to construct a voxel grid or point cloud. Well-established methods exist for localizing objects in each of these representations. That said, the choice of representation is only the first of many. We must further decide how many views to render, from where, and at what resolution to sample the field, before even considering architectural choices such as kernel sizes, strides, neighborhood radii and patch sizes.

Furthermore, to localize an object in an image or a voxel grid, 2D and 3D convolutional neural networks (CNNs) progressively aggregate information from neighboring pixels and voxels, respectively. PointNet++~\cite{qi2017pointnetplusplus} similarly groups neighboring points to learn features at different spatial scales. Even a vision transformer (ViT)~\cite{dosovitskiy2021imageworth16x16words} combines the pixels within each patch into a single embedding before applying self-attention across patches. 

In fitting the NeRF, however, we have already integrated observations of the scene from multiple viewpoints into a single set of parameters. Operating directly on this representation would allow us to predict a 3D bounding box in a single forward pass of a trained reader, avoiding the cost of rendering additional views, densely sampling the field, or aggregating information across the resulting views or samples.

In this work we investigate the accuracy and computational cost of regressing 3D bounding boxes directly from $\theta$. We focus on Tri-MipRF~\cite{hu2023trimiprftrimiprepresentationefficient}, which represents each scene using three learned feature planes and two small multilayer perceptrons (MLPs). How well can we localize an object from the feature planes alone, and how well can we do so from the MLP weights alone? Does giving a reader access to both improve localization?

Figure~\ref{fig:book_readout} shows how a reader uses the fitted feature planes and a supplied object category to predict a 3D box.

We study this question under deliberate constraints. Each video has one static target object from one of eight categories, and the category is given to the reader as an input. Every scene is fitted with the same Tri-MipRF architecture and initialization seed, so a given plane channel or MLP neuron starts from the same value in every field. Boxes are estimated from Objectron's multiview 2D annotations. These choices isolate whether geometry can be read from fitted parameters at all, and Section~\ref{sec:discussion} discusses what they leave open.

To study this we train Tri-MipRF models on real-world Objectron scenes and learn weight-space encoders that predict oriented 3D boxes from $\theta$ without rendering. To the best of our knowledge, this is the first work to localize objects in 3D from the weights of NeRFs fitted to real-world scenes. We make four contributions.
\textbf{(1) Weight-space localization at real-world scale.} Using the Objectron video dataset, we fit 12,491 Tri-MipRF models, pair each with an oriented 3D box, and draw every test scene from Objectron's official test split (Section~\ref{sec:dataset}).
\textbf{(2) Can a 3D bounding box be read from the parameters?} We train four plane reader architectures, five MLP-weight readers and 4x5 pairings under one recipe, and compare them with competitive baselines. We run controls to demonstrate that readers use information specific to the scene (Section~\ref{sec:results_main}).
\textbf{(3) How do weight space methods compare with rendering or querying the field?} On the four categories that MediaPipe Objectron supports, we measure the accuracy and end-to-end latency of our weight-space reader compared to render-and-detect with 2 to 32 views, and to PointNet/PointNet++ on density samples of the field. Accuracy is measured on the same 1,288 scenes for every method, and all timing uses the same 128 scenes and hardware (Section~\ref{sec:results_pareto}).
\textbf{(4) What limits the boxes?} An error analysis that replaces one predicted component at a time with its annotation shows that correcting the center gives the largest gain in overlap. Center placement is therefore the most promising target for more accurate bounding boxes (Section~\ref{sec:results_error_decomp}). 
\linespread{0.972}\selectfont
\setlength{\parskip}{4pt plus .4pt minus .5pt}
\section{Related Work}
\label{sec:related_work}
\paragraph{Neural Radiance Fields and Variants.}
Implicit Neural Representations model signals as continuous functions parameterized by neural network weights $\theta$. In the case of NeRFs, these weights are typically optimized through rendering losses against the original images. A Neural Radiance Field is a function $F_\theta: (\mathbf{x}, \mathbf{d}) \rightarrow (\sigma, \mathbf{c})$ mapping 3D positions $\mathbf{x}$ and viewing directions $\mathbf{d}$ to density $\sigma$ and color $\mathbf{c}$. To render a pixel, we cast a ray, sample $N$ points along it, query $F_\theta$ at each, and accumulate contributions by volume rendering,
\begin{equation}
C(\mathbf{r}) = \sum_{i=1}^{N} T_i \alpha_i \mathbf{c}_i, \quad
\begin{aligned}
\alpha_i &= 1 - \exp(-\sigma_i \delta_i) \\
T_i &= \prod_{j=1}^{i-1}(1-\alpha_j)
\end{aligned}
\end{equation}
where $\delta_i$ is the distance between adjacent samples, $\alpha_i$ the opacity, and $T_i$ the accumulated transmittance. Rendering a single image thus requires (rays $\times$ $N$ samples per ray) network evaluations. Classical NeRF~\cite{mildenhall2020nerfrepresentingscenesneural} feeds sinusoidally encoded inputs to an MLP whose weights take about 5\,MB, and needs about 1--2 days on one NVIDIA V100 to fit a scene and about 30 seconds to render each image.

Subsequent methods address these limitations along different axes. Instant-NGP \cite{M_ller_2022} replaces sinusoidal encoding with multi-resolution hash grids and spherical harmonics for directions, achieving training under three minutes and 30fps rendering, but the hash function maps 3D positions to random indices, stripping spatial locality from parameters. K-Planes \cite{fridovichkeil2023kplanesexplicitradiancefields} restores spatial interpretability by projecting 3D points onto learned feature planes. Mip-NeRF \cite{barron2021mipnerfmultiscalerepresentationantialiasing} improves rendering quality by modeling rays as conical frustums rather than points. Tri-MipRF \cite{hu2023trimiprftrimiprepresentationefficient} combines these advances, pairing tri-plane features with frustum-based sampling at hash-comparable training speeds, and is well suited to our use case where structured parameters and fast training of thousands of models are both critical.

\paragraph{Render-and-detect.}
A fitted NeRF and its camera poses can also supply images to an existing image-based detector. Cube R-CNN~\citep{brazil2023omni3d}, for example, predicts 3D boxes for many categories from a single image. We use MediaPipe Objectron~\citep{ahmadyan2020objectronlargescaledataset} because it was developed for Objectron and its released detectors cover the camera, chair, cup and shoe categories in our benchmark. Both methods then start with the same fitted scene and target category. Varying the view count measures what extra rendering buys in localization accuracy.

\paragraph{Query-and-detect.}
A second approach queries the field directly. NeRF-RPN~\citep{hu2023nerfrpn} samples a regular grid and uses a 3D network to propose boxes. Density alone gives the highest average precision at both overlap thresholds in its sampling ablation. NeRF-MAE~\citep{irshad2024nerfmaemaskedautoencodersselfsupervised} masks regions of a grid, learns to reconstruct colour and density, and transfers the encoder to tasks including detection. NeRF-Det~\citep{xu2023nerfdet} starts with posed images and trains a radiance-field branch alongside a detector. Its estimated opacity downweights features in empty space. We train PointNet and PointNet++ on coordinates and densities from the same fitted fields and target boxes used by our plane readers.

\paragraph{Weight Space Learning on INRs.}
In weight-space learning, neural network parameters are treated as a data modality, and a second network is trained to reason about, generate, or extract information from them. For NeRFs this enables direct understanding of the encoded 3D scene without rendering. inr2vec~\citep{deluigi2023deeplearningimplicitneural} encodes the weights of INRs representing 3D shapes into latents that support classification, interpolation and generation. This framework was subsequently extended to NeRFs with nf2vec~\citep{zamaRamirez2024nf2vec}. LLaNa \cite{amaduzzi2025scalingllanaadvancingnerflanguage} compresses NeRF parameters into a fixed-length token and feeds it to a large language model for text generation and question answering directly from $\theta$. Neural Functional Transformers (NFT)~\citep{zhou2023neuralfunctionaltransformers} and Deep Weight Space Networks (DWSNet)~\citep{navon2023equivariantarchitectureslearningdeep} classify MNIST images represented by SIRENs~\citep{sitzmann2020implicitneuralrepresentationsperiodic}. Graph-based methods \cite{ballerini2025weightspacerepresentationlearning} extend weight-space learning to diverse INR architectures including hash tables and tri-planes by reformatting parameters into graphs processed with a shared Graph Meta-Network. Much of the work on 3D weight-space learning considers isolated objects for tasks like classification~\citep{deluigi2023deeplearningimplicitneural,cardace2024neuralprocessingtriplanehybrid,zamaRamirez2024nf2vec}.

Processing network weights poses unique difficulties because functionally equivalent MLPs can differ both in random initialization and in permutations of hidden-layer neurons \cite{zaheer2018deepsets}~\cite{zhou2023permutationequivariantneuralfunctionals}. A seed-constrained approach, as in inr2vec, fits fields from a common initialization. Seed-agnostic readers can instead respect neuron relabeling through weight-space attention in NFT, equivariant linear layers in DWSNet, or message passing in Graph Meta-Networks~\citep{lim2023graphmetanetworksprocessingdiverse}. Another approach treats independent fits as different views during training~\citep{shamsian2024improvedgeneralizationweightspace}. Our fields share an initialization seed. This allows both families of reader to be compared while holding the fitting convention fixed.

The closest precedent for our plane encoders is the work of \citet{cardace2024neuralprocessingtriplanehybrid}. They show that a ResNet-50 or a transformer can classify objects directly from their learned tri-plane features, and use a transformer to segment object parts on ShapeNetPart. These tasks ask what an object is, on fields fitted to single, isolated objects. We ask where the object is in a real scene. We read its position, size and orientation from the mipmap planes of a NeRF fitted to a handheld video of the object in its surroundings, without sampling or rendering the field.
\section{Dataset}
\label{sec:dataset}

\paragraph{Source data and processing.}

Our research uses Objectron \cite{ahmadyan2020objectronlargescaledataset}, a public release of 14,588 mobile-phone videos with 3D object bounding-box annotations.\footnote{Public-release inventory: \url{https://github.com/google-research-datasets/Objectron}.} We work with eight categories, excluding bikes due to frequent multi-object scenes that conflict with our single-target localization focus. When several objects are annotated, we select the first object in the first annotated frame and follow its ID across views. For each scene, we recompute camera poses with COLMAP, as we observed drift in the supplied ARKit poses that led to noisy Tri-MipRF renderings. We center each reconstruction at the sparse point-cloud centroid and divide coordinates by the larger of the 97th-percentile sparse-point distance and the maximum camera-center distance, both measured from that centroid. We use $[-2,2]^3$ as the Tri-MipRF field domain. Using Objectron's provided 2D projections of bounding-box corners, we triangulate the corresponding 3D corners and construct joint and PCA cuboid fits. Among valid candidates, we select the cuboid whose projected outline best overlaps the annotated outlines across views, measured by median intersection-over-union (IoU). Full pipeline details are in Appendix~\ref{appendix:dataset_details}. The stored annotation is parameterized as a 9-dimensional vector:
\begin{equation}
\label{eq:bbox_target}
\mathbf{y} = [c_x, c_y, c_z, h, w, d, r_x, r_y, r_z]^\top
\end{equation}
where $(c_x, c_y, c_z)$ is the box center, $(h, w, d)$ are the dimensions, and $(r_x, r_y, r_z)$ are Euler angles in the NeRF coordinate frame.

We train a Tri-MipRF model for each scene reducing its default $512 \times 512$ planes to three feature planes of resolution $128 \times 128 \times 16$ (786,432 plane parameters) and a small MLP (approximately 80K parameters). Fitting takes a median of 172\,s per scene, excluding video preprocessing, COLMAP and label generation. Fields reach a mean held-out PSNR of 28.7\,dB. Appendix Table~\ref{tab:corpus_quality_storage} gives the field architecture and fitting settings.

\paragraph{Quality Control and Final Statistics.}

The target generation procedure works reliably for most scenes but fails for a subset due to factors such as insufficient frame coverage, triangulation instability, or annotation noise. We exclude scenes with missing cuboid annotations or invalid boxes, such as those with centers outside the localization range, degenerate side lengths, or corners behind the cameras (details in Appendix~\ref{appendix:dataset_details}).

The final dataset contains 12,491 scenes: 8,727 training, 1,250 validation, and 2,514 test scenes (Table~\ref{tab:objectron_counts}). Test scenes come from the official Objectron test partition.\footnote{Objectron's official training and test splits share 60 of the 2,505 distinct test videos (2.4\%). Each video is byte-identical across splits despite having different annotation IDs. Excluding these videos and weighting the rest equally changed mean 3D IoU by less than 0.004 for every method in Tables~\ref{tab:main} and~\ref{tab:pareto_subset}.} Validation scenes are selected deterministically from its training partition using class-proportional quotas and seed 42. Each sample consists of a Tri-MipRF checkpoint, including triplane parameters and MLP weights, paired with a 9-dimensional box annotation containing center, size, and Euler rotation.

\setlength{\parskip}{4.15pt plus .4pt minus .5pt}
\section{Method}
\label{sec:method}

Given a trained Tri-MipRF with parameters $\theta = \{\theta_{\text{planes}}, \theta_{\text{MLP}}\}$, we predict an oriented 3D bounding box directly from $\theta$ without rendering or querying the NeRF at inference time. The prediction head outputs a 12-dimensional vector.
\begin{equation}
\label{eq:bbox_prediction}
\hat{\mathbf{y}} = [\hat{c}_x, \hat{c}_y, \hat{c}_z, \hat{h}, \hat{w}, \hat{d}, \hat{r}_1, \hat{r}_2, \hat{r}_3, \hat{r}_4, \hat{r}_5, \hat{r}_6]^\top .
\end{equation}
Although annotations store rotations as Euler angles, direct differences between these angles can be misleading near the wraparound boundary. We instead predict a continuous 6D rotation representation in $\mathbb{R}^6$, following \citet{zhou2020continuityrotationrepresentationsneural}. The six values describe two 3D vectors, which we normalize and make perpendicular, then complete with their cross product to form a rotation matrix in $\mathrm{SO}(3)$. We also convert the target Euler angles to a rotation matrix and measure error using geodesic distance, the smallest rotation angle needed to align the predicted and target orientations.

We evaluate fully supervised localization across encoder architectures and additionally investigate self-supervised field-distillation pretraining for selected triplane encoders, followed by transfer to localization~\cite{newell2020usefulselfsupervisedpretrainingvisual}.

\subsection{Architecture}

\paragraph{Overview.}
Tri-MipRF represents each scene through three orthogonal learned feature planes (mipmaps) and MLP parameters. We compare readers for these parameter groups separately and jointly to assess their usefulness for 3D object localization. When both parameter groups are used, their embeddings are concatenated before the prediction head.

\begin{figure}[!t]
\centering
\begin{minipage}[c]{0.7\linewidth}
\includegraphics[width=\linewidth]{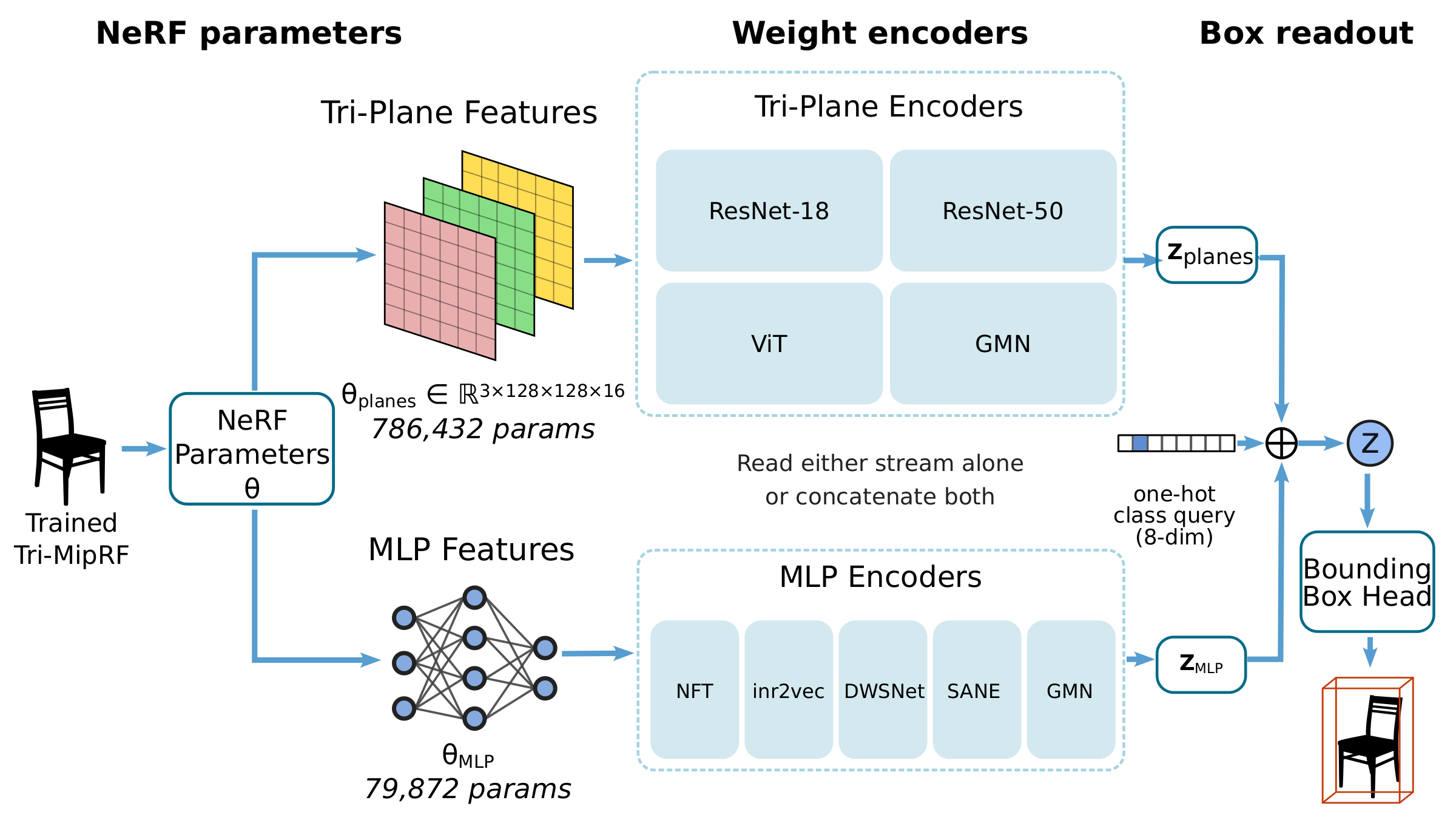}
\end{minipage}\hfill
\begin{minipage}[c]{0.275\linewidth}
\captionsetup{font=footnotesize,justification=raggedright,skip=0pt}
\captionof{figure}{\textbf{Reading scene parameters.} Plane-only, MLP-only and joint readers map a fitted Tri-MipRF to an embedding. Joint readers concatenate the two embeddings. An eight-dimensional class query is appended before box regression. In the fusion sweep, GMN pools planes to $64\times64$ before graph construction.}
\label{fig:architecture_overview}
\end{minipage}
\end{figure}

\paragraph{Triplane encoder.}

Like RGB images, the feature planes organize information on a regular spatial grid, with each location represented by 16 learned channels instead of three color channels (Figure~\ref{fig:triplane_mip_visualization}). To process Tri-MipRF feature planes, we adapt ResNet-50 and ResNet-18 \cite{he2015deepresiduallearningimage} by expanding the input convolution from three color channels to 16 learned feature channels. Before passing a plane to either ResNet, we standardize each of its 16 channels using the mean and standard deviation of that channel over the $128\times128$ grid. Our main ResNet-50 uses a separate backbone for each plane. The three backbones start with identical weights and are trained independently. In the shared variants, all three planes use the same backbone. We compare ImageNet and random initialization for the ResNet depths. In both cases the new input convolution is randomly initialized. Each plane is processed independently by the backbone, its feature map is global-average-pooled and projected to 256 dimensions using the same projection for all three planes. Finally the three plane vectors are concatenated into one 768-dimensional embedding.

We also evaluate a vision transformer (ViT) \cite{dosovitskiy2021imageworth16x16words}. We divide the feature planes into patches, add spatial-position and plane-identity embeddings, and process patches from all three planes jointly through self-attention. We use \(8\times8\) patches, producing 256 tokens per plane and a joint sequence of 768 tokens, each projected to 512 dimensions. After self-attention, we average the output tokens within each plane and project each plane vector to 256 dimensions, then concatenate them into a 768-dimensional embedding.

For graph-based encoding, we adopt the Graph Meta-Network (GMN) reader of \citet{ballerini2025weightspacerepresentationlearning}. To reduce training costs, we average-pool the planes to $64\times64$ in the full sweep, and we also train a GMN on the native $128\times128$ planes. This reader also produces a 768-dimensional embedding.

\paragraph{MLP weight encoder.}

MLP weights are a challenging modality because functionally equivalent networks can differ by initialization and by permutations of neurons within hidden layers. Reordering hidden neurons leaves the represented function unchanged when the corresponding rows of one layer and columns of the next, are reordered consistently. We evaluate inr2vec \cite{deluigi2023deeplearningimplicitneural}, SANE \cite{schurholt2024scalableversatileweightspace}, NFT \cite{zhou2023neuralfunctionaltransformers}, DWSNet \cite{navon2023equivariantarchitectureslearningdeep}, and GMN \cite{ballerini2025weightspacerepresentationlearning}; each produces a 256-dimensional embedding. Appendix Table~\ref{tab:reader_recipe} gives the configurations used here.

\paragraph{Prediction heads.}

\textbf{Bounding box head.} The downstream head concatenates the selected scene embedding---768 dimensions for planes, 256 for MLP weights, or 1024 for their concatenation---with a one-hot class encoding (8-dim), then applies a ReLU MLP with five hidden layers of 256 units each. The final layer outputs center, positive size, and R6 rotation, using softplus for size predictions and no activation for center or rotation. The class one-hot vector acts as the localization query.

\subsection{Training Strategies}
\label{sec:training_strategies}

\paragraph{Fully supervised training.}

In the fully supervised setting, we train the encoder and box head end-to-end from annotations for 150 epochs. Center and size use smooth L1 loss~\cite{girshick2015fastrcnn}. For rotation, we use the geodesic distance between the predicted and target rotation matrices, following the conversion described above.

We also include a soft IoU loss that approximates 3D intersection-over-union through Monte Carlo sampling. Full details are provided in Appendix~\ref{appendix:loss_details}.

\pagebreak
The final supervised loss is:
\begin{equation}
\mathcal{L}_{\text{supervised}} = \lambda_c \mathcal{L}_{\text{center}} + \lambda_s \mathcal{L}_{\text{size}} + \lambda_r \mathcal{L}_{\text{rot}} + \lambda_{\text{IoU}} \mathcal{L}_{\text{IoU}}
\end{equation}
with weights $\lambda_c = 25$, $\lambda_s = 10$, $\lambda_r = 1$, and $\lambda_{\text{IoU}} = 2$. Center and size losses are small in normalized scene units, so we weight them more heavily to bring all four terms to a similar scale early in training. We use these weights for every reader except when we vary the center loss weight in Section~\ref{sec:results_error_decomp}.

\begin{figure}[!t]
\centering
\begin{minipage}[c]{0.7\linewidth}
\includegraphics[width=\linewidth]{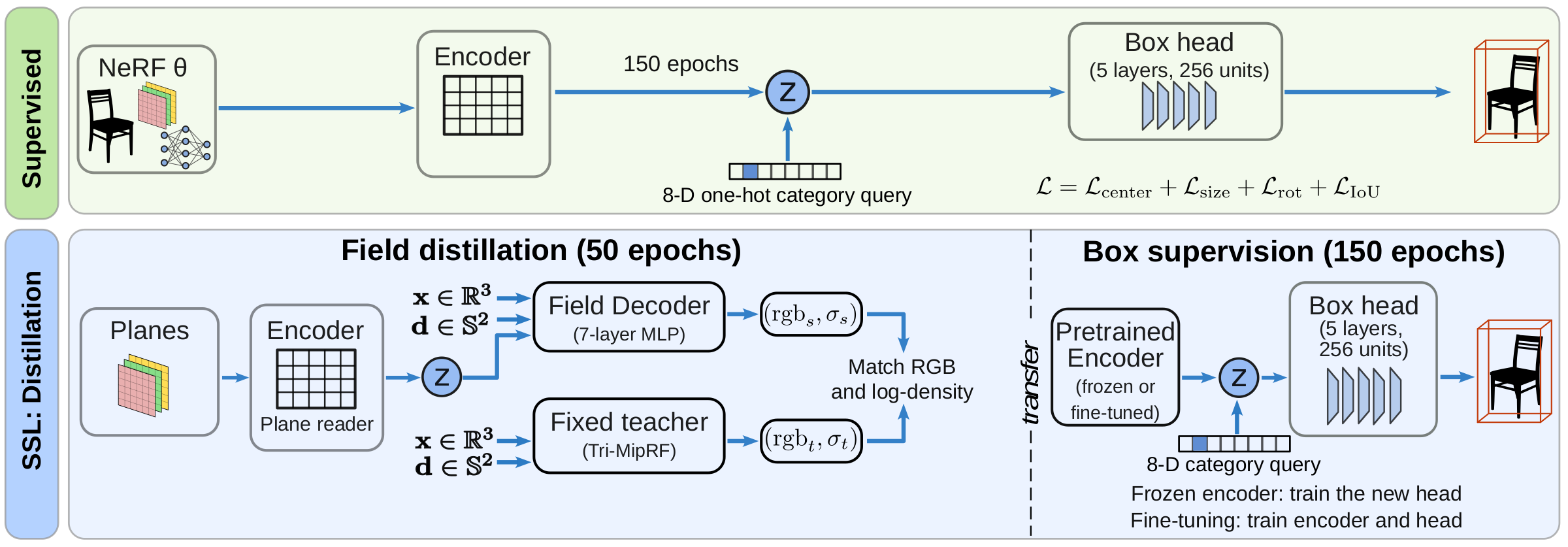}
\end{minipage}\hfill
\begin{minipage}[c]{0.275\linewidth}
\captionsetup{font=footnotesize,justification=raggedright,skip=0pt}
\captionof{figure}{\textbf{Training strategies.} Direct supervised localization uses 150 epochs. Selected plane encoders are also pretrained by field distillation from fixed Tri-MipRF colour and log-density targets. The validation-selected checkpoint of a 50-epoch distillation run is followed by 150 epochs of frozen transfer or fine-tuning with a new box head.}
\label{fig:training_strategies}
\end{minipage}
\end{figure}

\paragraph{Self-supervised pretraining.}

Over 150 epochs of supervised training, we revisit the same 8,727 box annotations, one per scene. During field distillation, each visit to a scene gives us 8,192 newly sampled locations, each with a density and colour target from the fitted Tri-MipRF. We hypothesize that this denser supervision could help the encoder retain spatial structure useful for localization. We pretrain selected triplane encoders for 50 epochs without box or class targets.

\textbf{Field decoder head.} For self-supervised field distillation, we attach an inr2vec-style pointwise field decoder \cite{deluigi2023deeplearningimplicitneural}. Given encoder embedding $\mathbf{z}$, query position $\mathbf{x}$, and view direction $\mathbf{d}$, the decoder predicts the teacher Tri-MipRF's local radiance and density values $(\text{rgb}, \sigma)$ using an MLP with six hidden layers of width 768. This pretraining objective supervises pointwise field values directly and does not volume-render images. The decoder is discarded after pretraining.

\textbf{Teacher field distillation:} Given Tri-MipRF feature planes, we encode them to $\mathbf{z}$ and sample 8,192 query positions $\mathbf{x}$ each time a scene is visited during training. Positions are sampled uniformly in the field's normalized $[0,1]^3$ coordinates, corresponding to the scene domain $[-2,2]^3$, with isotropic view directions $\mathbf{d}$. We query both the student decoder and the fixed teacher Tri-MipRF at these positions and directions, using the teacher's finest mip level:
\begin{align}
(\text{rgb}_s, \sigma_s) &= \text{Decoder}(\mathbf{z}, \mathbf{x}, \mathbf{d}) \\
(\text{rgb}_t, \sigma_t) &= \text{Teacher}(\mathbf{x}, \mathbf{d})
\end{align}
The distillation loss encourages the student to match the teacher's predictions \cite{hinton2015distillingknowledgeneuralnetwork}~\cite{wang2024distillnerfperceiving3dscenes}:
\begin{equation}
\begin{aligned}
\mathcal{L}_{\text{distill}} &= \lambda_{\text{rgb}}\operatorname{MSE}(\text{rgb}_s,\text{rgb}_t) \\
&\quad + \lambda_{\sigma}\operatorname{MSE}\!\left(\log(1+\sigma_s),\log(1+\sigma_t)\right)
\end{aligned}
\end{equation}
with $\lambda_{\text{rgb}} = \lambda_\sigma = 1$. RGB outputs are sigmoid-bounded to $[0,1]^3$ while $\sigma$ uses Tri-MipRF's truncated exponential activation. We select the pretraining checkpoint using validation field loss evaluated with fixed queries for each scene.

\textbf{Transfer to downstream task.} After pretraining, we discard the field decoder and attach a newly initialized bounding-box head. We evaluate frozen transfer, training only the head, and fine-tuning, training both the encoder and head using a training strategy comparable to fully supervised localization.

\section{Experiments}
\label{sec:experiments}

\paragraph{Experimental setup.}
We first compare how accurately we can localize an object from the Tri-MipRF feature planes, the MLP weights, or both together. Motivated by the denser supervision available from field queries (Section~\ref{sec:training_strategies}), we then test whether field distillation improves localization for selected plane encoders. Finally, we compare these models with baselines that sample field density or detect the object from rendered views.

\paragraph{Encoder configurations.}
For the planes, we evaluate ResNet-18 and ResNet-50, each with one backbone shared across planes or a separate backbone per plane, a ViT with $8\times8$ patches, and a GMN. For the MLP weights, we evaluate NFT, SANE, DWSNet, GMN and inr2vec (Section~\ref{sec:method}). We test each encoder on its own and pair each of the five MLP readers with the shared ResNets, the ViT and the GMN, concatenating the two embeddings before the localization head.

\paragraph{Training strategies.}
We investigate self-supervised training by pretraining ResNet-18 (ImageNet or random initialization), the separate ResNet-50 (ImageNet initialization) and ViT using field distillation. We either freeze the pretrained encoder or fine-tune it with the localization head. As a control, we also train the localization head with each encoder frozen at its initial weights to measure how much field distillation contributes to frozen transfer. Training hyperparameters and model-selection details are provided in Appendix~\ref{appendix:training_config}.

\paragraph{Baselines.}
Each baseline receives the object category, as do our main weight-space models.

\noindent\emph{Class prior.} We construct one fixed box per category. From the training boxes in each category, we compute both the mean and median center and dimensions and pair these with either the mean orientation or zero rotation. We use the combination with the highest mean validation IoU for every test scene in that category. This gives us a baseline prediction using the category alone.

\noindent\emph{Camera-path prior.} Object-centric videos circle the object, so the cameras alone suggest where it is. This prior keeps the class-prior box and moves its center to the point nearest to all of the scene's camera optical axes, using no images, field parameters or annotations. If the axes give no stable intersection, which happens for one test scene, the prior keeps the class-prior center.

\noindent\emph{Sampled density.} We sample each fitted Tri-MipRF on a uniform $64^3$ grid. Each point contains its 3D coordinates and $\log(1+\sigma)$, where $\sigma$ is the field density. We train PointNet~\cite{qi2017pointnet} and PointNet++~\cite{qi2017pointnetplusplus} separately to predict a bounding box from these points.

\noindent\emph{Render-and-detect.} To cover the recorded camera trajectory, we first sample up to 32 candidate poses at approximately equal intervals in frame index. We start with the two camera centers farthest apart in Euclidean distance, then repeatedly add the pose whose camera center is farthest from its nearest selected center. For each view budget $k \in \{2, 4, 8, 16, 32\}$, we render the Tri-MipRF from the first $k$ poses in this order, using all available poses if fewer than $k$ are recorded. The MediaPipe Objectron detector~\cite{ahmadyan2020objectronlargescaledataset} predicts the box corners in each rendered image. Using the known camera poses, we triangulate each corner across views and fit one oriented 3D box to the eight reconstructed corners. To keep the inputs close to those each model saw during training, we use two sets of fields fitted to the same scenes. For MediaPipe, we render views from fields fitted to the original RGB images. For the learned readers and all timing measurements, we use the original fields, whose image loader treated the blue channel as opacity.

\paragraph{Evaluation metrics.}
We report mean 3D IoU, computed exactly from the intersection volume of the predicted and annotated oriented boxes, on the 2,514 test scenes. We also report Success@0.25 and Success@0.50, the percentages of scenes whose IoU exceeds each threshold. For bottles and cups, we rotate the predicted box about its local \(y\)-axis through 100 equally spaced angles spanning a full turn, including both endpoints, and use the highest IoU with the ground-truth box. For all other categories, we score the predicted orientation directly. For render-and-detect, we compare all methods on the same 1,288 test scenes from the four supported categories (camera, chair, cup, and shoe). Scenes where detection or reconstruction fails receive zero IoU, which happens for 25\% of scenes at two views, 10\% at four and 3\% at 32.

\paragraph{Inference time.}
Given a fitted Tri-MipRF, we measure median localization time per scene on the same RTX 4500 Ada, processing one scene at a time with no competing GPU workload. We time 128 scenes, 32 per supported category, with three repetitions per scene. Timing begins when we read the scene inputs, including the fitted Tri-MipRF checkpoint, and ends when the predicted box is available on the CPU or the method reports a failure. This includes input preparation and transfer to the GPU. We load the trained readers once before timing and keep the OS file cache warm. For render-and-detect, we include the per-scene setup of the renderer and detector. Rendering runs on the GPU, and MediaPipe Objectron runs on its released CPU backend with four threads. At four views, rendering averages 266\,ms and detection 119\,ms of the 458\,ms mean time per scene. Appendix Figure~\ref{fig:inference_time_by_stage} breaks down the time spent reading parameters, querying field density, or rendering and detecting across different view counts.

\setlength{\parskip}{5.5pt plus .4pt minus .5pt}
\linespread{1}\selectfont
\section{Results}
\label{sec:results}

\compactsubsection{What the planes, MLP weights and object category contribute}{sec:results_main}
\label{sec:results_fusion}

To see which field parameters carry information about object location, we train encoders on the mipmap plane parameters, the MLP weights, or both. We compare them on all 2,514 test scenes across eight categories (Table~\ref{tab:main}). Our best model uses the planes alone, with a separate ResNet-50 for each plane. Separate backbones outperform a shared ResNet-50 at each of three matched seeds, averaging 0.301 versus 0.290 mean 3D IoU. Both are well above a prior that moves the class-prior box to where the cameras point (0.168). Giving each plane its own filters also nearly triples the number of parameters, from 24.5M to 71.6M. The sweep uses $64\times64$ planes for the graph encoder (GMN). Giving it the native $128\times128$ planes quadruples the number of input values and improves mean IoU by 0.015, but GMN still trails both ResNets (Appendix Table~\ref{tab:resolution_ablation}).

\begin{table}[!htb]
\centering
\caption{\textbf{Localization on all 2,514 test scenes.} All methods receive the category. Plane readers use native $128\times128$ planes. Trained readers report seed 42 or the mean and sample SD over seeds 42, 43 and 44. Success is the percentage above each IoU threshold. Parameter counts include the encoder and the box head. Our best Theta configuration used self-supervised weight reconstruction (W) to adapt the encoder. We then froze it for localization (Appendix Table~\ref{tab:theta_mlp}). Time is the median end-to-end time per scene, from reading the fitted field to the predicted box, on 128 scenes from the four categories MediaPipe supports, on one RTX 4500 Ada.}
\label{tab:main}
\small
\setlength{\tabcolsep}{5pt}
\renewcommand{\arraystretch}{1.15}
\begin{tabular*}{\linewidth}{@{\extracolsep{\fill}}lrrrrrr@{}}
\toprule
 & & & & \multicolumn{2}{c}{Success (\%)} & \\
\cmidrule(lr){5-6}
Method & Params (M) & Seeds & Mean IoU & IoU $>0.25$ & IoU $>0.50$ & Time (ms) \\
\midrule
\multicolumn{7}{@{}l}{\textit{Priors without field input}} \\
Class prior & -- & -- & 0.143 & 18.8 & 0.6 & -- \\
Camera-path prior & -- & -- & 0.168 & 25.5 & 3.7 & -- \\
\addlinespace
\multicolumn{7}{@{}l}{\textit{Density queried from the field at $64^3$ points}} \\
PointNet & 0.7 & 3 & $0.229 \pm 0.003$ & $43.3 \pm 0.8$ & $6.2 \pm 0.3$ & 13.3 \\
PointNet++ & 2.1 & 3 & $0.217 \pm 0.004$ & $40.5 \pm 0.8$ & $5.1 \pm 0.4$ & 29.0 \\
\addlinespace
\multicolumn{7}{@{}l}{\textit{MLP weights}} \\
DWSNet & 27.8 & 3 & $0.207 \pm 0.002$ & $36.4 \pm 0.6$ & $4.9 \pm 0.3$ & 30.1 \\
Theta-200M (W, frozen) & -- & 1 & 0.192 & 33.6 & 3.7 & -- \\
\addlinespace
\multicolumn{7}{@{}l}{\textit{Feature planes}} \\
ViT, $8\times8$ patches & 20.1 & 1 & 0.181 & 30.5 & 2.6 & 7.0 \\
GMN & 1.2 & 1 & 0.235 & 44.7 & 7.2 & 210.6 \\
ResNet-18$^{\dagger}$, shared & 11.8 & 3 & $0.284 \pm 0.002$ & $56.7 \pm 0.2$ & $12.4 \pm 0.5$ & 7.8 \\
ResNet-18$^{\dagger}$, separate & 34.2 & 3 & $0.295 \pm 0.001$ & $58.6 \pm 1.0$ & $14.2 \pm 0.6$ & 7.3 \\
ResNet-50$^{\dagger}$, shared & 24.5 & 3 & $0.290 \pm 0.002$ & $57.7 \pm 0.7$ & $13.0 \pm 0.6$ & 11.3 \\
ResNet-50$^{\dagger}$, separate & 71.6 & 3 & $\mathbf{0.301 \pm 0.002}$ & $\mathbf{60.2 \pm 0.7}$ & $\mathbf{14.4 \pm 0.6}$ & 11.5 \\
\addlinespace
\multicolumn{7}{@{}l}{\textit{Feature planes and MLP weights}} \\
ResNet-18$^{\dagger}$, shared + DWSNet & 39.3 & 3 & $0.284 \pm 0.002$ & $56.4 \pm 0.6$ & $11.9 \pm 0.2$ & 33.3 \\
ResNet-50$^{\dagger}$, shared + DWSNet & 52.0 & 3 & $0.289 \pm 0.004$ & $57.9 \pm 1.3$ & $12.7 \pm 0.2$ & 34.3 \\
\bottomrule
\end{tabular*}
\par\smallskip{\footnotesize $^{\dagger}$ ImageNet initialization of the ResNet backbone.\par}
\end{table}

The MLP weights also carry information about object location. Given the object category, all five MLP-only encoders in the supervised comparison achieve higher mean 3D IoU than the class prior. DWSNet performs best, reaching 0.207 mean IoU compared with 0.143 for the class prior. We also test Theta-200M~\citep{knyazev2026theta}, a weight-space foundation model trained to encode and decode neural network weights. At seed 42, we obtain 0.189 mean IoU with the pretrained encoder and 0.192 after fine-tuning it to reconstruct our MLP weights. In both cases we freeze the encoder for localization. DWSNet reaches 0.207 at the same seed (Appendix Table~\ref{tab:theta_mlp}). Adding DWSNet to a plane reader has little effect. With the shared ResNet-18, adding DWSNet leaves mean IoU at 0.284 over three seeds. With the shared ResNet-50, mean IoU goes from 0.290 to 0.289 over three seeds (Appendix Table~\ref{tab:supervised_compact}). DWSNet does not provide a gain.

On 1,250 validation scenes, the separate ResNet-50 reaches 0.300 mean 3D IoU with each scene's own mipmap planes. We then give the same trained encoder all three mipmap planes from a NeRF fitted to another scene of the same object category. We keep the original scene's category as the input to the box head and score the prediction against the original scene's ground-truth box. When we choose the other scene at random, mean IoU falls to 0.088. Choosing scenes with similar camera positions, viewing directions, frame counts and focal lengths gives 0.175 mean IoU. This is still 0.125 below the result with the original planes (paired 95\% CI 0.118 to 0.132, Appendix Table~\ref{tab:scene_identity_controls}). Across three seeds, training and evaluating the separate ResNet-50 without the one-hot category input reduces mean test IoU from 0.301 to 0.282 and Success@0.50 from 14.4\% to 9.9\%. Knowing the category helps the model predict the box, and the drop in overlap when we swap mipmap planes shows that the model also uses information specific to the scene to localize the object.

\compactsubsection{Localizing an object with and without rendering}{sec:results_pareto}

Given a fitted NeRF, how can we locate an object of a known category in the scene?

\begin{figure}[!htb]\centering
\vspace{6pt}
\includegraphics[width=\linewidth]{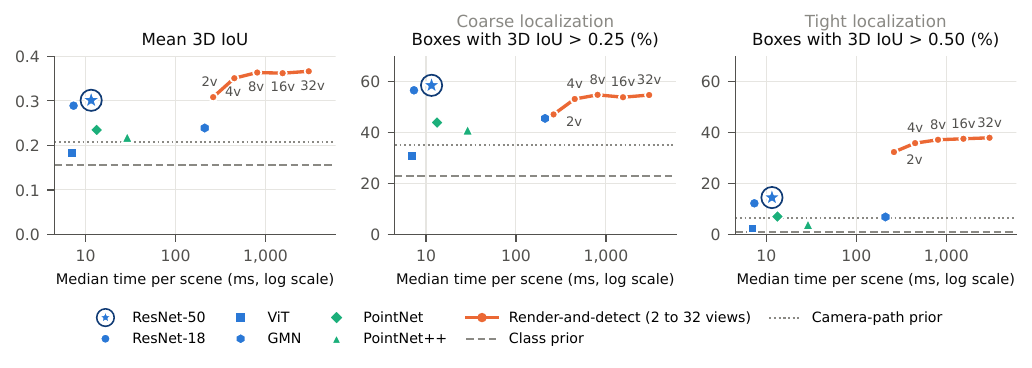}
\caption{\textbf{Localization accuracy and inference time.} All panels show accuracy at seed 42 on the 1,288 test scenes from the four categories supported by MediaPipe. Failed detections score zero. The orange curve connects render-and-detect with 2 to 32 rendered views. Blue markers are weight-space readers that use only the feature planes. PointNet and PointNet++ read points sampled from the field's density. Grey lines mark the class prior and the camera-path prior. Time is the median over 128 scenes, measured in one session on an RTX 4500 Ada GPU, with rendering on the GPU and MediaPipe on the CPU.}\label{fig:pareto}
\vspace{5pt}
\end{figure}

On the four Objectron categories supported by MediaPipe, four-view render-and-detect reaches a mean 3D IoU of 0.351 compared with 0.301 for the plane-only ResNet-50, but takes 39 times as long (450 versus 11.5\,ms). The two methods fail differently. The ResNet-50 places more boxes above 0.25 IoU than render-and-detect at any view count we test, including 32 views (58.5\% versus 54.7\%). Four-view render-and-detect returns no box in 130 scenes. Our reader still localizes the object above 0.25 IoU in 56 of them. Where both methods return a box, 60.3\% of our predictions and 59.2\% of the detections exceed this threshold. Render-and-detect produces tight boxes more often, with more than twice as many above 0.50 IoU even at two views (32.4\% versus 14.5\%) (Figure~\ref{fig:pareto}).

On the same scenes, the ResNet-50 and PointNet take 11.5 and 13.3\,ms per box, but encoding the planes gives higher mean 3D IoU than encoding the sampled point cloud (0.301 versus 0.234). The ResNet-50 also exceeds 0.50 IoU about twice as often as PointNet (14.5\% versus 7.1\% of scenes). PointNet++ is both slower and less accurate than PointNet on these scenes (0.218 mean 3D IoU in 29.0\,ms). If latency is the priority, the ResNet-18 with separate backbones offers a faster readout. It takes about half as long as the ResNet-50 once the inputs are ready. Its end-to-end time is 7.3\,ms, at a cost of 2.3 percentage points in Success@0.50 (Appendix Table~\ref{tab:pareto_subset}).

\compactsubsection{What limits box overlap}{sec:results_error_decomp}

Four-view detection produced tight boxes more often than our best weight-space model. To understand where the plane-only ResNet-50 loses overlap, we examine its predictions on the full test set at seed 42. For each box, we replace the center, side lengths, or rotation with ground truth, one component at a time. Correcting the center alone raises the fraction of boxes above 0.50 IoU from 15.1\% to 47.7\%, with the model's own side lengths and rotation still in place. Correcting either of those other components gives a smaller gain (Table~\ref{tab:error_decomp}). This points to center prediction as the first place to look for tighter boxes. At seed 42, however, increasing the center loss weight to $2\times$, $4\times$ or $8\times$ its original value did not improve mean 3D IoU (0.298--0.301 versus 0.304).

\begin{table}[!htb]
\centering
\caption{Component substitutions on all 2,514 test scenes at seed 42. Gain is the relative increase in mean 3D IoU over the original prediction.}
\label{tab:error_decomp}
\small
\setlength{\tabcolsep}{4pt}
\begin{tabular}{lrrrr}
\toprule
Ground-truth component & Mean IoU & Gain (\%) & Success@.25 (\%) & Success@.50 (\%) \\
\midrule
\multicolumn{5}{l}{\textit{ResNet-50$^{\dagger}$ (separate)}} \\
None (original prediction) & 0.304 & -- & 60.0 & 15.1 \\
Box center & 0.465 & +53.2 & 83.2 & 47.7 \\
Side lengths & 0.334 & +10.0 & 62.8 & 25.7 \\
Rotation & 0.321 & +5.7 & 63.2 & 18.7 \\
\bottomrule
\end{tabular}
\par\smallskip{\footnotesize $^{\dagger}$ ImageNet initialization of the ResNet triplane backbone.\par}
\end{table}

\compactsubsection{Learning to read the planes}{sec:results_training}

\paragraph{ImageNet initialization.}
We train the same plane-only ResNet-50 on the same box annotations, starting either from ImageNet weights or from random initialization. Over seeds 42, 43 and 44, ImageNet initialization raises its mean 3D IoU by 0.015 on average, and the gain is positive at every seed. The shared ResNet-18 gains 0.016 across the same three seeds (Appendix Table~\ref{tab:architecture_controls}).

\paragraph{Self-supervised learning from the fitted fields.}
To isolate the effect of distillation, we start from the same weights and train a box head on each encoder frozen either before or after distillation. The frozen ViT gives better boxes after distillation, while the frozen ResNets give better boxes with their initial features. When we fine-tune on box annotations, ViT still benefits from distillation, while both ResNets perform about as well as training directly on boxes (Appendix Table~\ref{tab:main_comparison}).

\begin{figure}[!htb]
  \centering
  \includegraphics[width=0.755\linewidth]{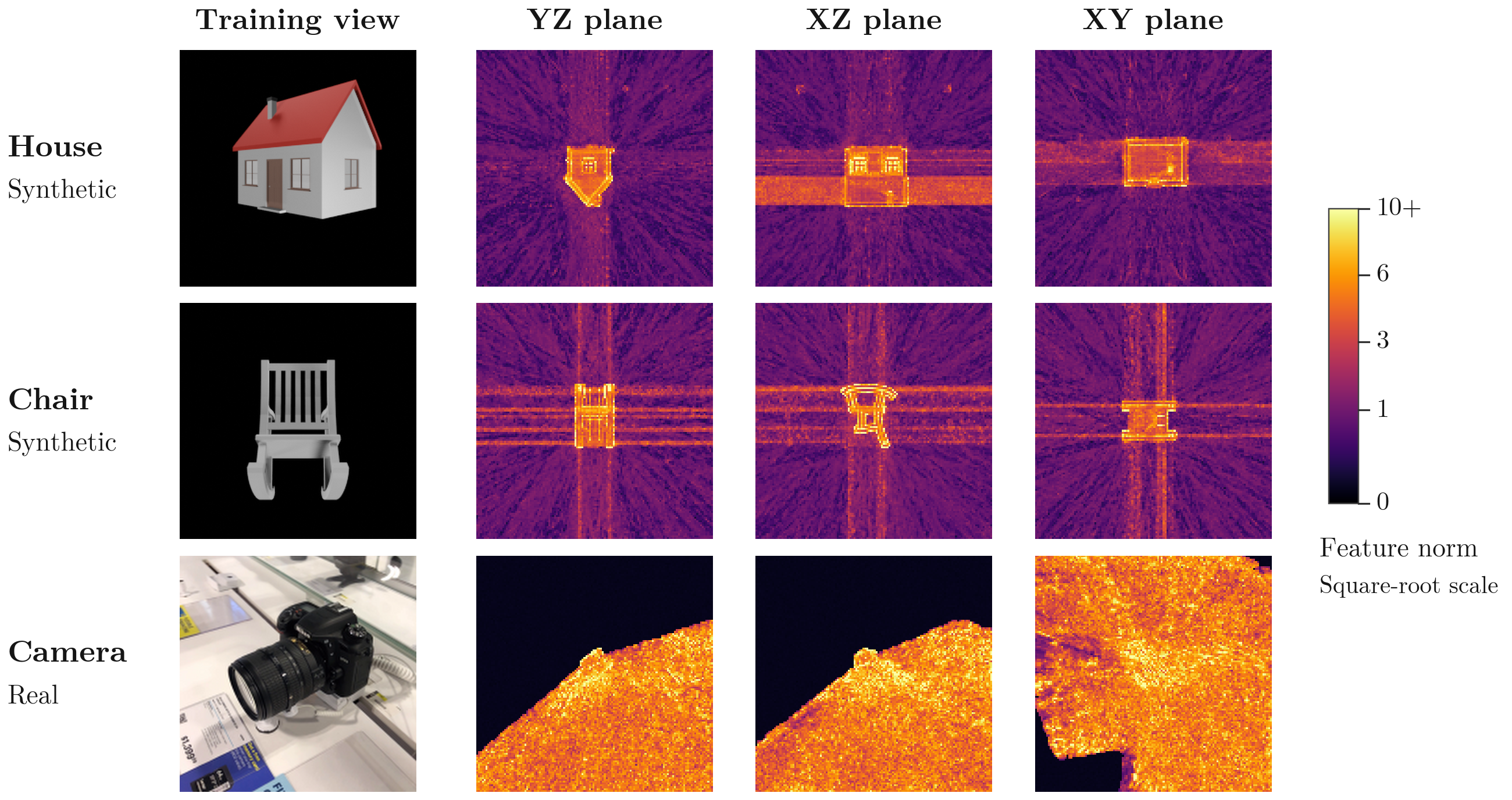}
  \caption{\textbf{Feature planes from three fitted fields.}
  Each row shows one training view and the three learned planes in field
  coordinates. The synthetic house and rocking chair are from
  Objaverse~\cite{deitke2022objaverseuniverseannotated3d}. The camera is
  from Objectron~\cite{ahmadyan2020objectronlargescaledataset}.
  Color shows the $\ell_2$ norm of the 16 feature channels at each
  location, using the same square-root scale as Figure~\ref{fig:book_readout}.}
  \label{fig:triplane_mip_visualization}
\end{figure}

\setlength{\parskip}{7pt plus .4pt minus .5pt}
\section{Discussion}
\label{sec:discussion}

Our results show that a single trained reader can locate an object of a known category in a real scene directly from the three mipmap planes of its fitted NeRF. Reading the planes is fast and reliable for coarse localization, while rendering views gives tighter boxes at a much higher cost.

\paragraph{What could the field's MLP add?}
We know that the planes carry scene-specific geometry, since another scene's planes reduce overlap even with the category and target box fixed. Given only the MLP weights and the category, all five encoders in the supervised comparison beat the class prior (Appendix Table~\ref{tab:supervised_compact}), but joining an MLP embedding to the shared plane encoder adds little (Table~\ref{tab:main}). The geometry we can read therefore sits mainly in the spatial planes, and a reader that treats them as images recovers it without integrating information across all of $\theta$. Per scene, the two streams still disagree. At seed 42 the MLP-only reader beats the plane reader on nearly a quarter of test scenes, mostly where the object sits close to its category's usual box (Appendix Table~\ref{tab:mlp_wins_by_placement}).

\paragraph{Learning from one box per scene.}
ImageNet initialization helps both ResNet depths, so features learned from photographs transfer to planes that store learned scene features rather than colour. Field distillation offers many more targets per scene. After fine-tuning, the largest gain in mean IoU is for the ViT. The ResNets stay close to direct box supervision. What could we ask an encoder to predict from a fitted scene that would help it learn where objects are, even before we give it box annotations?

\paragraph{Limitations.}
We localize one supplied category in Objectron scenes. All fields share the Tri-MipRF architecture, initialization seed and $128\times128$ plane resolution. Transfer to fields fitted with other seeds, plane resolutions or representations remains open. The cuboids are reconstructed from multiview annotations. Agreement on withheld views tests their consistency but does not supply independent physical ground truth. Our latency assumes the field already exists. It excludes pose estimation and the median 172\,s needed to fit a field on prepared inputs.

\section{Conclusion}
\label{sec:conclusion}

We extend weight-space learning from classification on isolated objects to geometric regression on real-world scenes, showing that 3D boxes can be decoded directly from NeRF parameters without rendering. On the four supported categories, the plane-only ResNet-50 gives faster, more frequently accurate coarse localizations than four-view MediaPipe Objectron. Rendering views of the NeRF and detecting the object in 2D gives tighter boxes, but four views take 39 times as long as reading the planes. Replacing the predicted center with the ground-truth center improves Success@0.50 more than correcting either the size or the orientation.

The systematic evaluation gives practical guidance for triplane-based NeRFs: CNNs transfer effectively to triplane features, ImageNet initialization improves mean 3D IoU for both plane-only ResNets, DWSNet is the strongest MLP-only encoder by mean IoU, and field distillation improves frozen transfer for ViT but reduces it for both ResNets. While the MLP weights carry information about object location, how to effectively integrate this information with the triplane embeddings remains an open question. Concatenating the two embeddings changed the shared ResNet-50's mean 3D IoU from 0.290 to 0.289 across three seeds.

Future work should explore multi-object architectures without class-conditioned queries and better ways to fuse the plane and MLP streams, letting them interact before each is pooled into a summary, as the NeRF itself does when its MLP decodes the plane features. We are preparing a separate dataset of fitted Objectron fields for this line of research.

\clearpage

\bibliographystyle{tmlr}
\bibliography{main}

\clearpage
\appendix
\setlength{\parskip}{5pt plus .4pt minus .5pt}
\section{Supplementary Comparisons}
\label{appendix:main_tables}
\begingroup
\setlength{\intextsep}{9pt}
\setlength{\parskip}{2pt}
\renewcommand{\arraystretch}{1.045}
\begin{table}[H]
\centering
\caption{\textbf{Accuracy and latency on the four supported categories.} Accuracy uses all 1,288 test scenes from the categories supported by MediaPipe at seed 42, and failed detections score zero. Time is the median per scene over the 128 timing scenes, measured in one session on an RTX 4500 Ada GPU, with rendering on the GPU and MediaPipe on the CPU. Relative time uses the separate plane-only ResNet-50 as the reference. Separate readers use one backbone per feature plane, and shared readers apply one backbone to all three.}
\label{tab:pareto_subset}
\small
\setlength{\tabcolsep}{4pt}
\resizebox{\linewidth}{!}{%
\begin{tabular}{lrrrrr}
\toprule
Method & Mean IoU & Success@.25 (\%) & Success@.50 (\%) & ms & Relative time ($\times$) \\
\midrule
\multicolumn{6}{l}{\textit{Plane readers}} \\
ResNet-50$^{\dagger}$ (separate) & 0.301 & 58.5 & 14.5 & 11.5 & 1.00 \\
ResNet-50$^{\dagger}$ (shared) & 0.291 & 56.4 & 13.4 & 11.3 & 0.98 \\
ResNet-18$^{\dagger}$ (separate) & 0.289 & 56.6 & 12.3 & 7.3 & 0.64 \\
ResNet-18$^{\dagger}$ (shared) & 0.290 & 57.5 & 12.7 & 7.8 & 0.68 \\
ViT ($8\times8$ patches) & 0.183 & 30.7 & 2.4 & 7.0 & 0.61 \\
GMN ($128\times128$) & 0.239 & 45.6 & 6.9 & 210.6 & 18.27 \\
\addlinespace[2pt]
\multicolumn{6}{l}{\textit{Planes + MLP}} \\
ResNet-18$^{\dagger}$ (shared) + inr2vec & 0.288 & 56.6 & 13.7 & 7.9 & 0.68 \\
ResNet-18$^{\dagger}$ (shared) + DWSNet & 0.285 & 56.8 & 12.0 & 33.3 & 2.89 \\
ResNet-50$^{\dagger}$ (shared) + inr2vec & 0.293 & 58.9 & 12.8 & 11.5 & 1.00 \\
ResNet-50$^{\dagger}$ (shared) + DWSNet & 0.293 & 59.4 & 11.0 & 34.3 & 2.98 \\
\addlinespace[2pt]
\multicolumn{6}{l}{\textit{Density queries}} \\
PointNet & 0.234 & 43.9 & 7.1 & 13.3 & 1.15 \\
PointNet++ & 0.218 & 41.0 & 4.0 & 29.0 & 2.52 \\
\addlinespace[2pt]
\multicolumn{6}{l}{\textit{Render and detect}} \\
2 views & 0.308 & 47.1 & 32.4 & 261.6 & 22.7 \\
4 views & 0.351 & 53.2 & 35.9 & 449.7 & 39.0 \\
8 views & 0.363 & 54.8 & 37.2 & 808.1 & 70.1 \\
16 views & 0.362 & 53.9 & 37.6 & 1{,}548.4 & 134.3 \\
32 views & 0.366 & 54.7 & 38.0 & 3{,}021.9 & 262.2 \\
\addlinespace[2pt]
\multicolumn{6}{l}{\textit{Priors}} \\
Class prior & 0.157 & 23.1 & 0.9 & -- & -- \\
Camera-path prior & 0.207 & 35.2 & 6.4 & -- & -- \\
\bottomrule
\end{tabular}
}
\par\smallskip{\footnotesize $^{\dagger}$ ImageNet initialization of the ResNet triplane backbone.\par}
\end{table}

\begin{table}[H]
\centering
\caption{The public-video column follows the Objectron README. Its bike row lists 476 videos, while the bike index contains 472 IDs. The remaining columns count retained fields with eligible targets. Test membership follows the official partition. Bikes are excluded.}
\label{tab:objectron_counts}
\small
\begin{tabular}{lrrrrr}
\toprule
Category & Public videos & Train & Validation & Test & Included \\
\midrule
Bike & 476 & -- & -- & -- & -- \\
Book & 2,024 & 1,210 & 173 & 346 & 1,729 \\
Bottle & 1,928 & 1,054 & 152 & 301 & 1,507 \\
Camera & 815 & 542 & 77 & 159 & 778 \\
Cereal box & 1,609 & 1,099 & 156 & 313 & 1,568 \\
Chair & 1,943 & 1,206 & 173 & 349 & 1,728 \\
Cup & 2,204 & 1,321 & 190 & 378 & 1,889 \\
Laptop & 1,473 & 914 & 131 & 266 & 1,311 \\
Shoe & 2,116 & 1,381 & 198 & 402 & 1,981 \\
\midrule
Total & 14,588 & 8,727 & 1,250 & 2,514 & 12,491 \\
\bottomrule
\end{tabular}
\end{table}

\clearpage
\setlength{\intextsep}{4pt}
\setlength{\parskip}{0pt}
\renewcommand{\arraystretch}{0.9}
\begin{table}[H]
\centering
\caption{\textbf{Supervised learning and field-distillation transfer.} Plane-only readers on all 2,514 test scenes at seed 42. The first two columns of scores freeze the initial or distilled encoder and train a new box head. Fine-tuning updates both. The distilled columns start from the validation-selected checkpoint of a 50-epoch field run. All box heads train for 150 epochs. Box-trained checkpoints are selected on validation data. Success is the percentage of scenes with IoU strictly above each threshold.}
\label{tab:main_comparison}\label{tab:frozen_initialization_controls}
\small
\setlength{\tabcolsep}{4pt}
\resizebox{\linewidth}{!}{%
\begin{tabular*}{\linewidth}{@{\extracolsep{\fill}}llrrrr@{}}
\toprule
Plane reader & Metric & Frozen at init. & Frozen after distill. & Fine-tuned & Supervised \\
\midrule
ResNet-50$^{\dagger}$, separate & Mean 3D IoU & 0.220 & 0.206 & 0.303 & 0.304 \\
 & Success@0.25 (\%) & 40.3 & 37.4 & 60.5 & 60.0 \\
 & Success@0.50 (\%) & 4.9 & 3.8 & 14.9 & 15.1 \\
\addlinespace[2pt]
ResNet-18$^{\dagger}$, shared & Mean 3D IoU & 0.229 & 0.206 & 0.286 & 0.287 \\
 & Success@0.25 (\%) & 43.4 & 37.9 & 55.8 & 56.6 \\
 & Success@0.50 (\%) & 5.7 & 3.7 & 12.3 & 12.8 \\
\addlinespace[2pt]
ResNet-18 (random), shared & Mean 3D IoU & 0.227 & 0.202 & 0.265 & 0.265 \\
 & Success@0.25 (\%) & 42.6 & 36.4 & 51.0 & 52.3 \\
 & Success@0.50 (\%) & 6.0 & 3.0 & 9.8 & 9.7 \\
\addlinespace[2pt]
ViT, $8\times8$ patches & Mean 3D IoU & 0.173 & 0.204 & 0.193 & 0.181 \\
 & Success@0.25 (\%) & 29.1 & 36.5 & 33.3 & 30.5 \\
 & Success@0.50 (\%) & 2.5 & 3.9 & 3.5 & 2.6 \\
\bottomrule
\end{tabular*}%
}
\par\smallskip{\footnotesize $^{\dagger}$ ImageNet initialization of the ResNet backbone. Its 16-channel input convolution starts from random weights.\par}
\end{table}

\begin{table}[H]
\centering
\caption{\textbf{Plane-resolution comparison.} Each native plane has $128\times128\times16$ values. We average-pool each plane before applying the lower-resolution readers. All rows use seed 42 and the same 2,514 test scenes.}
\label{tab:resolution_ablation}
\small
\setlength{\tabcolsep}{4pt}
\begin{tabular*}{\linewidth}{@{\extracolsep{\fill}}lrrrr@{}}
\toprule
Reader / resolution & Plane values & Mean IoU & Success@.25 (\%) & Success@.50 (\%) \\
\midrule
GMN, $32\times32$ & 49,152 & 0.216 & 41.1 & 5.7 \\
GMN, $64\times64$ & 196,608 & 0.220 & 41.7 & 5.6 \\
GMN, $128\times128$ & 786,432 & 0.235 & 44.7 & 7.2 \\
ResNet-18$^{\dagger}$, $64\times64$ & 196,608 & 0.247 & 48.1 & 8.2 \\
ResNet-18$^{\dagger}$, $128\times128$ & 786,432 & 0.287 & 56.6 & 12.8 \\
\bottomrule
\end{tabular*}
\par\smallskip{\footnotesize $^{\dagger}$ ImageNet initialization of the ResNet triplane backbone.\par}
\end{table}

\begin{table}[H]
\centering
\caption{\textbf{Architecture and initialization controls.} Each block starts from a reference reader and changes one setting per row. $\Delta$ is the change in mean 3D IoU from that block's reference. All rows use the 2,514 test scenes. The upper panel uses seed 42 and 150 supervised epochs. The lower panel repeats five matched comparisons over seeds 42, 43 and 44. Each row subtracts the run without the change from the run with it. Its interval is a paired-scene bootstrap that conditions on the observed training seeds, and SD is the sample standard deviation across those seeds.}
\label{tab:architecture_controls}\label{tab:paired_seed_comparisons}
\small
\setlength{\tabcolsep}{4pt}
\begin{tabular*}{\linewidth}{@{\extracolsep{\fill}}lrrrr@{}}
\toprule
Reader and change & Mean 3D IoU & $\Delta$ & Success@0.25 (\%) & Success@0.50 (\%) \\
\midrule
\multicolumn{5}{@{}l}{\textit{ResNet-18$^{\dagger}$, reference with a shared backbone and class input}} \\
Reference & 0.287 & -- & 56.6 & 12.8 \\
Separate backbones & 0.293 & $+0.006$ & 57.7 & 13.5 \\
Random initialization & 0.265 & $-0.022$ & 52.3 & 9.7 \\
No class input & 0.265 & $-0.022$ & 53.9 & 7.3 \\
\addlinespace[4pt]
\multicolumn{5}{@{}l}{\textit{ResNet-50$^{\dagger}$, reference with separate backbones and class input}} \\
Reference & 0.304 & -- & 60.0 & 15.1 \\
Shared backbone & 0.288 & $-0.016$ & 57.2 & 13.1 \\
Random initialization & 0.283 & $-0.021$ & 55.8 & 13.0 \\
No class input & 0.281 & $-0.023$ & 56.6 & 9.7 \\
\bottomrule
\end{tabular*}
\par\smallskip
\begin{tabular*}{\linewidth}{@{\extracolsep{\fill}}lrrr@{}}
\toprule
\multicolumn{4}{@{}l}{\textit{Matched changes over seeds 42, 43 and 44}} \\
Change & $\Delta$ mean IoU & 95\% scene interval & Seed SD \\
\midrule
ImageNet initialization, shared ResNet-18 & +0.0161 & [+0.0135, +0.0188] & 0.0053 \\
ImageNet initialization, separate ResNet-50 & +0.0146 & [+0.0121, +0.0172] & 0.0061 \\
Class input, separate ResNet-50 & +0.0189 & [+0.0163, +0.0214] & 0.0034 \\
DWSNet added, shared ResNet-50 & $-0.0012$ & [$-0.0030$, +0.0008] & 0.0060 \\
Field distillation, frozen ViT & +0.0324 & [+0.0291, +0.0358] & 0.0023 \\
\bottomrule
\end{tabular*}
\par\smallskip{\footnotesize $^{\dagger}$ ImageNet initialization of the ResNet backbone, except in the random-initialization rows. The 16-channel input convolution always starts from random weights.\par}
\end{table}

\clearpage
\setlength{\intextsep}{9pt}
\setlength{\parskip}{2pt}
\renewcommand{\arraystretch}{1.04}
\begin{table}[H]
\centering
\caption{\textbf{Scene-specific plane information.} The separate ResNet-50 (R50, epoch 90) and shared ResNet-18 (R18, epoch 93) use their validation-selected checkpoints at seed 42. On the same 1,250 validation scenes, we replace all three planes together and keep the recipient category and ground-truth box fixed. Each donor condition averages three same-class assignments per recipient. We choose the other scenes either at random or by minimizing differences in the estimated point the cameras look toward, mean camera position, spread of camera positions, consistency of viewing directions, frame count and focal lengths relative to image dimensions. The drop is the paired decrease in mean 3D IoU from the same reader with its own planes. The 95\% intervals use 5,000 recipient bootstrap samples stratified by category. Strict IoU omits the class-symmetry adjustment. Center error is Euclidean distance in normalized field units. The fixed class template uses training annotations, and the selected template also uses validation scores for selection.}
\label{tab:scene_identity_controls}
\small
\setlength{\tabcolsep}{4pt}
\resizebox{\linewidth}{!}{%
\begin{tabular}{lrrrrrr}
\toprule
Reader and planes & Mean IoU & Drop [95\% CI] & Strict IoU & Center error & IoU > 0.25 & IoU > 0.50 \\
\midrule
R50$^{\dagger}$, own planes & 0.300 & -- & 0.296 & 0.078 & 57.4\% & 16.3\% \\
R50$^{\dagger}$, scene with similar camera views & 0.175 & 0.125 [0.118, 0.132] & 0.172 & 0.114 & 28.2\% & 2.0\% \\
R50$^{\dagger}$, randomly chosen scene & 0.088 & 0.212 [0.203, 0.220] & 0.086 & 0.156 & 8.9\% & 0.4\% \\
R18$^{\dagger}$, own planes & 0.280 & -- & 0.275 & 0.080 & 55.3\% & 11.8\% \\
R18$^{\dagger}$, scene with similar camera views & 0.174 & 0.105 [0.099, 0.112] & 0.171 & 0.114 & 28.5\% & 2.6\% \\
R18$^{\dagger}$, randomly chosen scene & 0.087 & 0.192 [0.185, 0.200] & 0.085 & 0.155 & 9.2\% & 0.5\% \\
Fixed class template & 0.131 & -- & 0.128 & 0.122 & 16.1\% & 0.6\% \\
Validation-selected class template & 0.136 & -- & 0.134 & 0.122 & 17.4\% & 0.9\% \\
\bottomrule
\end{tabular}
}
\par\smallskip{\footnotesize $^{\dagger}$ ImageNet initialization of the ResNet triplane backbone.\par}
\end{table}

\begin{table}[H]
\centering
\caption{\textbf{Field architecture, fitting and reconstruction quality.} Each field uses the training and validation camera views within one video. PSNR is measured on held-out views of that video. The summary covers all 12,491 retained fields. Storage is the size of the complete checkpoint.}
\label{tab:corpus_quality_storage}
\small
\setlength{\tabcolsep}{4pt}
\resizebox{\linewidth}{!}{%
\begin{tabular*}{\linewidth}{@{\extracolsep{\fill}}lp{0.73\linewidth}@{}}
\toprule
Component & Specification \\
\midrule
Feature planes & Three $128\times128\times16$ planes, six mip levels, 786,432 learned values. \\
Density MLP & $48\to128\to128\to16$. One density output and 15 features for colour. \\
Colour MLP & $32\to128\to128\to128\to128\to3$. Inputs are 15 features, 16 direction terms and a constant one. \\
Checkpoint layout & 79,872 stored values. Removing padded RGB output rows leaves 78,208 weights. \\
Field fitting & Seed 42, 15,001 iterations, evaluation every 5,000 steps. Adaptive batches start at 4,096 or 512 rays. \\
Training objective & Smooth L1 on rendered RGB. AdamW with base rate 0.002 and a $10\times$ plane rate. \\
\bottomrule
\end{tabular*}%
}
\par\smallskip
\resizebox{\linewidth}{!}{%
\begin{tabular*}{\linewidth}{@{\extracolsep{\fill}}lrrrr@{}}
\toprule
Measurement & Mean & Median & 10th pct. & 90th pct. \\
\midrule
Held-out PSNR (dB) & 28.72 & 28.89 & 24.41 & 32.77 \\
Fitting time (s) & 154.17 & 172.20 & 117.92 & 176.39 \\
Checkpoint storage (MiB) & 13.31 & 13.31 & 13.31 & 13.31 \\
\bottomrule
\end{tabular*}%
}
\end{table}

\begin{table}[H]
\centering
\caption{\textbf{Field-distillation fit and cost.} Validation losses of the checkpoint selected by validation field loss from each 50-epoch distillation run, with fixed queries per validation scene. RGB MSE and log-density MSE are the two terms of the distillation loss. GPU-hours are the wall time of each run on one GPU, including teacher queries. They are not comparable across GPU types.}
\label{tab:ssl_field_cost}
\small
\setlength{\tabcolsep}{4pt}
\resizebox{\linewidth}{!}{%
\begin{tabular}{lrrrlr}
\toprule
Pretrained plane encoder & Selected epoch & RGB MSE & Log-density MSE & GPU & GPU-hours \\
\midrule
ResNet-18$^{\dagger}$ & 26 & 0.0842 & 0.1888 & RTX A6000 & 3.0 \\
ResNet-18 (random) & 23 & 0.0843 & 0.1894 & RTX A6000 & 3.0 \\
ResNet-50$^{\dagger}$ (separate) & 32 & 0.0830 & 0.1853 & A100 & 20.9 \\
ViT (8$\times$8 patches) & 32 & 0.0846 & 0.1889 & RTX A6000 & 4.5 \\
\bottomrule
\end{tabular}
}
\par\smallskip{\footnotesize $^{\dagger}$ ImageNet initialization of the ResNet triplane backbone.\par}
\end{table}

\endgroup
\clearpage

\section{Dataset Details}
\label{appendix:dataset_details}

\subsection{Frame Sampling and Pose Estimation}

For each video, we extract every second frame along with its 2D bounding box corner annotations. We then recompute camera poses using COLMAP structure-from-motion rather than relying on the provided ARKit poses. COLMAP provides camera intrinsics (pinhole model) via \texttt{cameras.txt} and extrinsics (world-to-camera transforms as quaternions and translations) via \texttt{images.txt}.

\subsection{Scene Normalization}

After COLMAP reconstruction, we compute the centroid $\mathbf{c}$ of all sparse 3D points and their radial distances from this centroid. We use a 97th-percentile radial cutoff to estimate the point-cloud radius, excluding approximately the most distant 3\% of points from the scale estimate. The centroid is not recomputed after this filtering. We define the scene radius as the maximum of this cutoff radius and the maximum camera-center distance from the centroid. This scene radius determines the normalization scale factor $s = 1 / r_{\text{scene}}$.

World points use $\mathbf{x}'=s(\mathbf{x}-\mathbf{c})$, with the same translation and scale applied to camera centers and target geometry. The retained field has domain $[-2,2]^3$. Normalization and the field domain are distinct choices. Camera-axis conversions used when constructing ray poses do not imply an additional rotation of the label's world coordinates. The labels are field-aligned in normalized COLMAP world coordinates. Their ordered corners and center/size/Euler parameters are checked for consistency. We screen target centers against $[-1.5,1.5]^3$ with the numerical tolerance given below.

\subsection{Target Generation}

In 1,742 of the 12,491 scenes, more than one object is annotated. We select the first object in the first annotated frame and keep its ID across views. Across three seeds, the separate ResNet-50 averages 0.317 IoU on the 2,169 test scenes with one annotated object and 0.200 on the 345 with several. Shoes account for 251 of the latter. We match frames by image filename and triangulate its eight semantic corners with eight iterations of robust reweighted ray intersection. We construct a corrected PCA cuboid and a joint-fit cuboid from those observations. The PCA candidate uses a proper orthogonal frame, aligns its axis permutations and signs to the semantic corners, and retains the 1.05 side-length expansion. The joint candidate optimizes center, rotation, and log side lengths with a soft-$L_1$ multiview reprojection loss. Residuals are normalized by each annotated image-plane box diagonal. It uses no post-fit size expansion.

Selection first restricts the candidate pool to geometrically valid, positive-depth candidates compatible with the reader's numeric ranges. Within that pool, we select the highest median projected convex-hull IoU on the fitting views. PCA wins numerical ties and can be selected even when the joint candidate is eligible. If neither candidate is eligible, the scene is marked training-ineligible. The final experimental population contains 12,292 joint-selected and 199 PCA-selected labels. Improvement on the selection metric is not independent evidence of physical 3D accuracy.

\subsection{Tri-MipRF Training Configuration and Recorded Cost}

For every included scene, the stored fitting sidecar records wall time for the field-fitting call on already prepared inputs. Internal evaluation and rendering are included. Video extraction, COLMAP, target generation, and data transfer before the fitting call are excluded. The records combine heterogeneous hosts and workloads, and do not support an end-to-end preprocessing time or a controlled comparison between GPU models.

\subsection{Compute and Asset Licenses}

The separate ResNet-50 took 5.4 GPU-hours for 150 supervised epochs on one RTX A6000 at seed 42.

The fields and box targets in this paper are derived from Objectron's videos, annotations and camera metadata, which are released under the Computational Use of Data Agreement 1.0 (C-UDA-1.0). Any data we derive from them and share will keep attribution to Objectron and follow its terms. We use MediaPipe Objectron as the render-and-detect baseline; MediaPipe is released under Apache-2.0. We use TorchVision ImageNet-pretrained ResNet weights for transfer experiments and follow the corresponding model-weight terms. We cite the Tri-MipRF paper and adapt the Tri-MipRF architecture; the public Tri-MipRF repository does not appear to state an explicit open-source license, so we do not assign a permissive license to that upstream code. The synthetic house and rocking chair in Figure~\ref{fig:triplane_mip_visualization} are from Objaverse~\citep{deitke2022objaverseuniverseannotated3d}.

\subsection{Eligibility and Annotation Confidence}

The protocol separates numerical eligibility from confidence screening. A valid label must have finite positive side lengths, mutually consistent ordered corners and center/size/rotation parameters, and positive corner depths in evaluated cameras. The reader-compatibility checks require center coordinates with absolute value at most $1.50001$ and side lengths in $[10^{-4},10^3]$. We exclude 29 of the 12,520 labeled scenes on these criteria. A further completed field without a label was already excluded.

For confidence assessment, annotated views are divided into five consecutive blocks. Candidates are fitted and selected on blocks 0, 2 and 4 and evaluated on blocks 1 and 3, then the roles are reversed. Thus, withheld annotations do not select the fitting method. Projected convex-hull IoU is independent of corner ordering. Projected corner error uses a one-to-one assignment and is normalized by the annotated box diagonal. The screen requires held-out median hull IoU at least 0.5, normalized corner error at most 0.15, no nonpositive depths, center disagreement at most 0.1 box diagonals, and a symmetric volume ratio at most 1.5. These checks measure reprojection agreement and fitting stability, not independent 3D ground truth.

Of the 12,491 included scenes, 12,293 pass the confidence screen, 183 fail it, and 15 have no assessable passing result. The latter 198 scenes remain in the main population with flags. They are not removed by the numerical-eligibility filter. Across three seeds, the separate ResNet-50 has mean 3D IoU of 0.304 on the 2,477 confidence-passing test scenes and 0.301 on all 2,514.

\subsection{Official Scene Partition and Validation Selection}

We preserve the official Objectron test membership for included scenes. The public test lists for our eight categories contain 2,818 scene IDs. Of these, 300 lack an available labeled field, and four further scenes fail the final eligibility checks, leaving 2,514 test scenes. None is reassigned to training or validation.

Validation was selected from available official training scenes, with a target of approximately 10\% of the whole available population. Integer class quotas use the largest-remainder rule, and candidates within each class are ranked by SHA-256 of \texttt{42:<scene>}. The last eligibility exclusions remove 23 training, two validation, and four test scenes without reshuffling retained scenes, giving 8,727/1,250/2,514. One released book scene, \texttt{book\_batch\_3\_18}, is absent from the official train/test index and is explicitly assigned to training only. This exception does not alter the test partition.

We found byte-identical videos under different annotation IDs in Objectron's official training and test splits. We excluded the 60 test videos also used for training or validation and averaged scores first within each remaining video, then across videos (2,445 overall and 1,239 for the four supported categories). For the separate ResNet-50 in Table~\ref{tab:main}, mean 3D IoU across three seeds increased by 0.18\%.

\section{MLP Weight Encoder Details}
\label{appendix:mlp_encoders}

This section describes the five MLP weight encoders in the supervised comparison.

\textbf{inr2vec} \cite{deluigi2023deeplearningimplicitneural}. This method processes neurons within each layer using projection layers, then applies symmetric operations (such as mean pooling) to compose layer-wise embeddings. These layer embeddings are combined across layers to produce the final encoding.

\textbf{SANE} \cite{schurholt2024scalableversatileweightspace}. SANE treats each row of a weight matrix (the incoming connections to a neuron) as a token. These per-neuron tokens are processed using a transformer encoder with attention-based mechanisms.

\textbf{NFT (Neural Functional Transformers)} \cite{zhou2023neuralfunctionaltransformers}. NFT processes weight tensors using self-attention operations that are equivariant to neuron permutations. Weight matrices are treated as token sequences, and the attention mechanism's inherent set-processing properties provide minimal equivariance (equivariant only to true neuron permutations, not false symmetries).

\textbf{DWSNet (Deep Weight Space Networks)} \cite{navon2023equivariantarchitectureslearningdeep}. DWSNet constructs linear layers that commute with permutation actions on weight spaces. The architecture builds equivariance through carefully designed linear operations that respect the symmetry structure of neural networks.

\textbf{GMN (Graph Metanetworks)} \cite{lim2023graphmetanetworksprocessingdiverse}. GMN represents the MLP as a directed graph where neurons are nodes and weights are edge features. A message-passing network processes this graph and averages transformed edge features for the final embedding.

\begin{table}[H]
\centering
\caption{\textbf{Reader architectures and training settings.} Outputs are scene embedding dimensions before the category query. Joint readers concatenate a plane and an MLP embedding. Weight readers use the unpacked density and colour matrices. The box head and category input are described in Section~\ref{sec:method}.}
\label{tab:reader_recipe}
\small
\setlength{\tabcolsep}{4pt}
\resizebox{\linewidth}{!}{%
\begin{tabular*}{\linewidth}{@{\extracolsep{\fill}}llp{0.59\linewidth}r@{}}
\toprule
Input & Reader & Encoding and pooling & Output \\
\midrule
Planes & ResNet-18/50$^{\dagger}$ & Shared or separate backbones. Pool each plane and project to 256. & 768 \\
 & ViT & $8\times8$ patches. Six width-512 blocks with eight heads. Pool per plane. & 768 \\
 & GMN & Four width-128 graph blocks. Mean over transformed edges. $32^2$, $64^2$ or $128^2$ planes. & 768 \\
MLP weights & inr2vec & Project rows to 128. Average within layers and use attention across layers per branch. & 256 \\
 & SANE & 787 padded rows of width 129. Three width-256 blocks with eight heads. Mean over rows. & 256 \\
 & NFT & Four width-128 equivariant blocks with eight heads. Four readout queries per branch. & 256 \\
 & DWSNet & Three width-32 equivariant layers. Pool to 128 per branch and concatenate. & 256 \\
 & GMN & Four width-128 graph blocks on parameter edges. Mean over transformed edges. & 256 \\
Density & PointNet & Pointwise widths 64, 64, 128, 256. Global maximum and projection. & 768 \\
 & PointNet++ & Two neighbourhood stages and a global stage of width 1,024. Project to 768. & 768 \\
\bottomrule
\end{tabular*}%
}
\par\smallskip
\resizebox{\linewidth}{!}{%
\begin{tabular*}{\linewidth}{@{\extracolsep{\fill}}lrrlr@{}}
\toprule
\multicolumn{5}{l}{\textit{Training settings for compact readers}} \\
Training stage & Epochs & Effective batch & Initial learning rates & Weight decay \\
\midrule
Direct box supervision & 150 & 32 & $10^{-4}$ encoder and head & $10^{-4}$ \\
Field distillation & 50 & 128 & $5\times10^{-5}$ encoder, $10^{-4}$ decoder & $10^{-5}$ \\
Frozen transfer & 150 & 32 & $10^{-4}$ box head & $10^{-4}$ \\
Fine-tuning & 150 & 32 & $10^{-4}$ encoder and box head & $10^{-4}$ \\
\bottomrule
\end{tabular*}%
}
\par\smallskip{\footnotesize $^{\dagger}$ ResNets use ImageNet initialization where indicated in the results. Random starts are evaluated separately. The 16-channel input convolution is randomly initialized in both cases.\par}
\end{table}

\section{Loss Function Details}
\label{appendix:loss_details}

This section provides the complete mathematical formulation of our training objective.

\subsection{Center Loss}

We apply smooth L1 loss (Huber loss) to the predicted center:
\begin{equation}
\mathcal{L}_{\text{center}} = \text{SmoothL1}(\text{clamp}(\hat{c}, -100, 100), c, \beta=0.5)
\end{equation}
where $\hat{c}$ and $c$ are predicted and ground truth centers. Clamping prevents extreme predictions during early training. Smooth L1 loss uses squared error for differences smaller than $\beta$ and L1 for larger differences:
\begin{equation}
\text{SmoothL1}(x, y, \beta) = \begin{cases}
\frac{1}{2\beta}(x-y)^2 & \text{if } |x-y| < \beta \\
|x-y| - \frac{\beta}{2} & \text{otherwise}
\end{cases}
\end{equation}

\subsection{Size Loss}

Similarly, we apply smooth L1 loss to dimensions:
\begin{equation}
\mathcal{L}_{\text{size}} = \text{SmoothL1}(\text{clamp}(\hat{s}, 10^{-4}, 10^3), \text{clamp}(s, 10^{-4}, 10^3), \beta=0.5)
\end{equation}
where $\hat{s}$ and $s$ are predicted and ground truth sizes. Clamping ensures physically valid dimensions.

\subsection{Rotation Loss}

We use the geodesic distance on SO(3). The predicted R6 representation $\hat{r} \in \mathbb{R}^6$ is converted to a rotation matrix $\hat{R}$ via Gram-Schmidt orthonormalization:
\begin{align}
\mathbf{b}_1 &= \frac{\hat{r}_{1:3}}{||\hat{r}_{1:3}||} \\
\mathbf{b}_2 &= \frac{\hat{r}_{4:6} - (\hat{r}_{4:6} \cdot \mathbf{b}_1)\mathbf{b}_1}{||\hat{r}_{4:6} - (\hat{r}_{4:6} \cdot \mathbf{b}_1)\mathbf{b}_1||} \\
\mathbf{b}_3 &= \mathbf{b}_1 \times \mathbf{b}_2
\end{align}

The ground truth rotation matrix $R$ is computed from Euler angles $(r_x, r_y, r_z)$ using $R=R_z(r_z)R_y(r_y)R_x(r_x)$. The geodesic distance is:
\begin{equation}
\mathcal{L}_{\text{rot}} = \frac{1}{B} \sum_{i=1}^B \arccos\left(\text{clamp}\left(\frac{\text{trace}(\hat{R}_i^\top R_i) - 1}{2}, -1+\epsilon, 1-\epsilon\right)\right)
\end{equation}
where $B$ is the batch size and $\epsilon = 10^{-6}$ for numerical stability. This measures the minimum rotation angle (in radians) required to align the predicted and ground truth boxes.

\subsection{Soft IoU Loss}

For training, we replace the hard test of whether a point lies inside a box with a soft, differentiable occupancy function. For evaluation, we compute the exact 3D IoU.

We sample $N = 1024$ points uniformly within an expanded axis-aligned region enclosing both the predicted and ground truth boxes. The sampling bounds are computed without gradients. For each sampled point $\mathbf{p}$, let $\mathbf{u}$ denote its coordinates in a box's local frame and $\mathbf{h}$ the box's half side lengths, with a small positive numerical offset. We compute soft occupancy using sigmoid functions applied to margins normalized by these half side lengths:
\begin{equation}
o_{\text{box}}(\mathbf{p}) = \prod_{j=1}^{3} \operatorname{sigmoid}\!\left(\tau \frac{h_j-|u_j|}{h_j}\right)
\end{equation}
where $\tau = 20$ controls sharpness. Normalizing the margins makes the smoothing relative to box size. Higher values of $\tau$ produce sharper transitions, closer to hard occupancy.

Intersection and union are approximated via:
\begin{align}
\text{intersection} &\approx \frac{1}{N} \sum_{i=1}^N o_{\text{pred}}(\mathbf{p}_i) \cdot o_{\text{gt}}(\mathbf{p}_i) \\
\text{union} &\approx \frac{1}{N} \sum_{i=1}^N \left(o_{\text{pred}}(\mathbf{p}_i) + o_{\text{gt}}(\mathbf{p}_i) - o_{\text{pred}}(\mathbf{p}_i) \cdot o_{\text{gt}}(\mathbf{p}_i)\right)
\end{align}

The soft IoU loss is:
\begin{equation}
\mathcal{L}_{\text{IoU}} = 1 - \frac{\text{intersection}}{\text{union}}
\end{equation}

This Monte Carlo approximation is differentiable with respect to the box parameters and provides gradient signal for optimizing geometric overlap.

\section{Downstream Encoder Training Configuration}
\label{appendix:training_config}

The compact weight-space readers train for 150 supervised epochs with an effective batch size of 32, AdamW, learning rate $10^{-4}$, weight decay $10^{-4}$, cosine annealing~\cite{loshchilov2017sgdrstochasticgradientdescent}, and gradient clipping at norm 1.0. Models are selected by validation IoU.

Field-distillation pretraining runs for 50 epochs with an effective batch size of 128 and 8,192 query points per scene. The encoder learning rate starts at $5\times10^{-5}$ and the field-decoder learning rate at $10^{-4}$, with weight decay $10^{-5}$. The pretraining checkpoint is selected by validation field loss using fixed queries per scene. Both frozen transfer and fine-tuning then use 150 supervised epochs and the same effective batch size of 32. Frozen transfer updates only the new bounding-box head, holding encoder parameters and BatchNorm statistics fixed. Fine-tuning starts both the encoder and new head at learning rate $10^{-4}$.

\section{Additional Results}
\label{appendix:additional_results}

\subsection{Evaluation metrics and inference time}

Latency in Figure~\ref{fig:pareto} and Table~\ref{tab:pareto_subset} is measured at batch size one with warm OS file caches and freshly computed renders, embeddings and predictions. All methods are timed in one session, each in a fresh process with four untimed warm-up scenes and three passes over the 128 timing scenes. We use PyTorch 2.10, CUDA 12.8 and MediaPipe 0.10.21 with four CPU threads. The encoders use FP32 with TF32 disabled, and the native density-query kernels use FP16 internally. The separate ResNet-50 takes 11.5\,ms end to end and the separate ResNet-18 takes 7.3\,ms.

\begin{figure}[H]
\centering
\includegraphics[width=\linewidth]{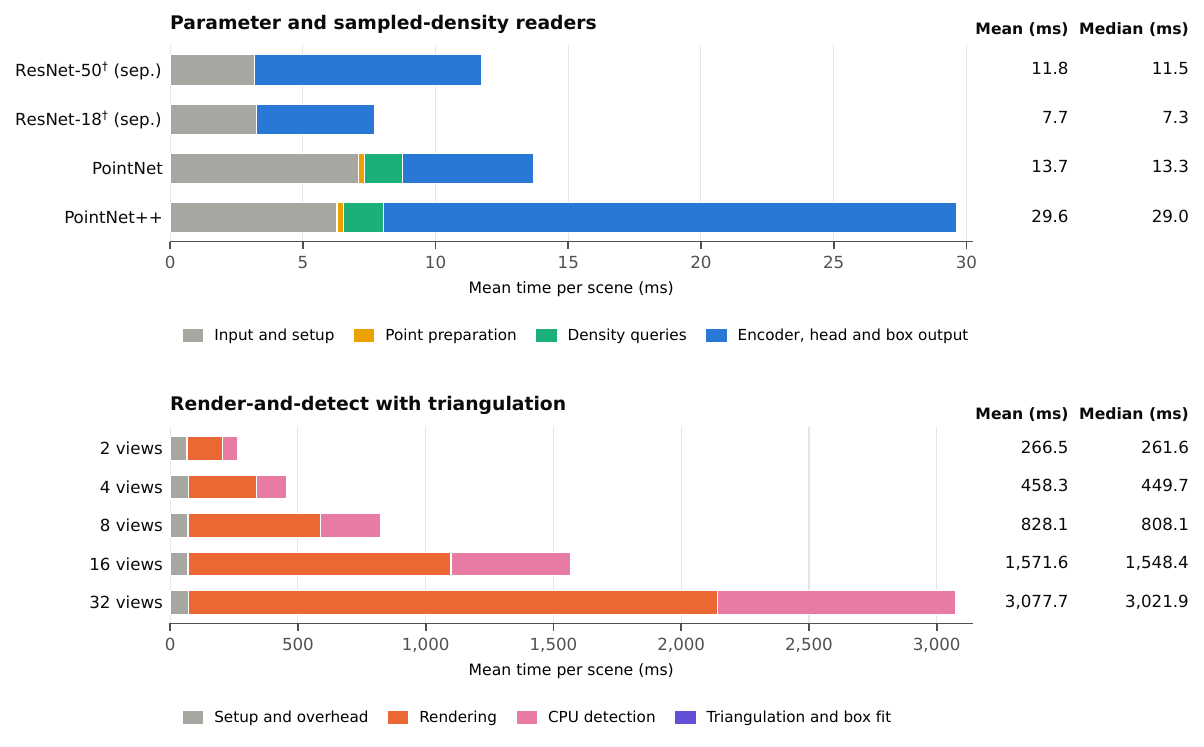}
\caption{Inference time by stage on the same 128 scenes, with three trials per scene on one RTX 4500 Ada. The bars give mean stage times in milliseconds. A dagger marks ImageNet initialization of the ResNet triplane backbone. The rightmost column gives the end-to-end medians used in Figure~\ref{fig:pareto}. The panels have different horizontal scales. Both point models query all $64^3$ grid locations. For render-and-detect, setup includes loading the scene and initializing the renderer and detector. The final stage includes triangulation and cuboid fitting.}
\label{fig:inference_time_by_stage}
\end{figure}

\renewcommand{\arraystretch}{1.2}
\subsection{Supervised encoders}

Table~\ref{tab:supervised_compact} gives the results for each plane encoder and MLP encoder, alone and together. Field-distillation results and frozen controls appear in Table~\ref{tab:main_comparison}.

\begin{table}[H]
\centering
\caption{\textbf{Supervised plane and MLP readers.} Cells with $\pm$ report the mean and sample standard deviation over seeds 42, 43 and 44, as in Table~\ref{tab:main}. Other cells use one seed-42 run. All use validation-selected checkpoints. IoU is mean 3D IoU. Success is the percentage of the 2,514 test scenes with IoU strictly above 0.25 or 0.50. Plane GMN uses $64\times64$ inputs.}
\label{tab:supervised_compact}
\footnotesize
\setlength{\tabcolsep}{3pt}
\begin{tabular*}{\linewidth}{@{\extracolsep{\fill}}llrrrrrr@{}}
\toprule
Plane reader & Metric & Plane only & inr2vec & SANE & NFT & DWSNet & GMN \\
\midrule
MLP only & Mean IoU & -- & 0.188 & 0.187 & 0.201 & $0.207\pm0.002$ & 0.171 \\
 & Success@.25 & -- & 32.1 & 32.5 & 36.0 & $36.4\pm0.6$ & 28.4 \\
 & Success@.50 & -- & 3.2 & 3.5 & 3.7 & $4.9\pm0.3$ & 1.9 \\
\addlinespace[3pt]
ResNet-18$^{\dagger}$ & Mean IoU & $0.284\pm0.002$ & 0.284 & 0.284 & 0.277 & $0.284\pm0.002$ & 0.278 \\
 & Success@.25 & $56.7\pm0.2$ & 56.5 & 56.1 & 54.3 & $56.4\pm0.6$ & 54.7 \\
 & Success@.50 & $12.4\pm0.5$ & 12.9 & 12.3 & 10.5 & $11.9\pm0.2$ & 11.1 \\
\addlinespace[3pt]
ResNet-50$^{\dagger}$ & Mean IoU & $0.290\pm0.002$ & 0.290 & 0.286 & 0.286 & $0.289\pm0.004$ & 0.283 \\
 & Success@.25 & $57.7\pm0.7$ & 58.8 & 57.8 & 57.2 & $57.9\pm1.3$ & 56.7 \\
 & Success@.50 & $13.0\pm0.6$ & 12.5 & 11.3 & 11.3 & $12.7\pm0.2$ & 11.7 \\
\addlinespace[3pt]
ViT & Mean IoU & 0.181 & 0.180 & 0.182 & 0.187 & 0.185 & 0.183 \\
 & Success@.25 & 30.5 & 31.1 & 30.9 & 32.4 & 31.5 & 31.7 \\
 & Success@.50 & 2.6 & 2.2 & 2.7 & 2.5 & 3.2 & 2.9 \\
\addlinespace[3pt]
GMN & Mean IoU & 0.220 & 0.180 & 0.205 & 0.204 & 0.209 & 0.222 \\
 & Success@.25 & 41.7 & 30.5 & 36.5 & 37.0 & 36.8 & 42.6 \\
 & Success@.50 & 5.6 & 3.1 & 3.9 & 4.2 & 5.0 & 5.5 \\
\bottomrule
\end{tabular*}
\par\smallskip{\footnotesize $^{\dagger}$ ImageNet initialization with a fresh 16-channel input convolution. ResNet backbones are shared across planes.\par}
\end{table}

We first adapt Theta-200M~\citep{knyazev2026theta} to the 78,208 weights of the density and colour MLPs through self-supervision. With the decoder fixed, we fine-tune the encoder for 50 epochs to reconstruct the weights (W) or to reconstruct the weights and match the hidden activations (W+A). We use the feature planes and camera poses, then run them through the MLPs to obtain the activation targets.

For localization, we freeze each adapted encoder. For each of the eight MLP weight matrices, we average the token embeddings produced by Theta, excluding padding. We then concatenate the resulting vectors and project them to 256 dimensions. We append the one-hot object category and train the projection and box head for 150 epochs. For comparison, we repeat this step with the original pretrained encoder, either freezing it or fine-tuning it jointly with the projection and box head.

\begin{table}[H]
\centering
\caption{\textbf{Reading the MLP weights with Theta.} All readers use the MLP weights and the object category at seed 42. We select checkpoints by validation IoU and report results on the same 2,514 test scenes. W and W+A denote adaptation to reconstruct the weights alone or to also match hidden activations.}
\label{tab:theta_mlp}
\small
\begin{tabular*}{\linewidth}{@{\extracolsep{\fill}}lrrr@{}}
\toprule
Reader & Mean 3D IoU & Success@0.25 (\%) & Success@0.50 (\%) \\
\midrule
DWSNet & 0.2066 & 35.9 & 5.0 \\
Theta, frozen & 0.1892 & 32.7 & 2.8 \\
Theta, fine-tuned & 0.1849 & 31.9 & 2.2 \\
Theta, W then frozen & 0.1917 & 33.6 & 3.7 \\
Theta, W+A then frozen & 0.1888 & 33.4 & 3.1 \\
\bottomrule
\end{tabular*}
\end{table}

\clearpage
\subsection{Per-Class Performance}

Table~\ref{tab:supervised_by_class} reports mean 3D IoU and Success@0.50 by category, with four-view render-and-detect on its four supported categories. Chairs are the easiest category for all 29 supervised readers in Table~\ref{tab:supervised_compact}, and shoes are the hardest for 24 of them. The class prior also scores highest on chairs, which suggests that part of this ordering comes from how consistently each category is placed and sized in the fields. With the separate ResNet-50 processing only the planes, chairs have the highest success rate and shoes the lowest.

\begin{table}[H]
\centering
\caption{\textbf{Localization by category.} The class prior predicts one box per category. The reader median is the median, over the 29 supervised readers of Table~\ref{tab:supervised_compact} at seed 42, of each reader's mean 3D IoU. The separate plane-only ResNet-50 uses seed 42. Four-view render-and-detect uses triangulated corners, and failed reconstructions score zero. Success is the percentage with IoU strictly above 0.50. Pooled rows weight each scene equally. The n/a entries denote unsupported categories or an unavailable eight-category aggregate.}
\label{tab:supervised_by_class}
\small
\setlength{\tabcolsep}{4pt}
\resizebox{\linewidth}{!}{%
\begin{tabular}{lrrrrrrr}
\toprule
 & & \multicolumn{2}{c}{Mean 3D IoU} & \multicolumn{2}{c}{ResNet-50$^{\dagger}$} & \multicolumn{2}{c}{Render-and-detect} \\
\cmidrule(lr){3-4}\cmidrule(lr){5-6}\cmidrule(lr){7-8}
Category & Scenes & Class prior & Reader median & Mean IoU & Success (\%) & Mean IoU & Success (\%) \\
\midrule
Book & 346 & 0.136 & 0.208 & 0.288 & 13.0 & n/a & n/a \\
Bottle & 301 & 0.125 & 0.201 & 0.322 & 18.3 & n/a & n/a \\
Camera & 159 & 0.146 & 0.210 & 0.278 & 9.4 & 0.242 & 25.2 \\
Cereal box & 313 & 0.103 & 0.185 & 0.326 & 20.4 & n/a & n/a \\
Chair & 349 & 0.191 & 0.298 & 0.422 & 32.4 & 0.625 & 75.9 \\
Cup & 378 & 0.159 & 0.200 & 0.304 & 14.0 & 0.249 & 17.7 \\
Laptop & 266 & 0.150 & 0.217 & 0.289 & 10.5 & n/a & n/a \\
Shoe & 402 & 0.129 & 0.164 & 0.203 & 1.5 & 0.251 & 22.4 \\
\midrule
Supported categories & 1,288 & 0.157 & 0.216 & 0.301 & 14.5 & 0.351 & 35.9 \\
All categories & 2,514 & 0.143 & 0.209 & 0.304 & 15.1 & n/a & n/a \\
\bottomrule
\end{tabular}%
}
\par\smallskip{\footnotesize $^{\dagger}$ ImageNet initialization of the ResNet backbone. Its 16-channel input convolution starts from random weights.\par}
\end{table}

\subsection{Where the MLP-Only Reader Wins}

Table~\ref{tab:mlp_wins_by_placement} compares the MLP-only DWSNet reader and the class prior with the separate ResNet-50, scene by scene, at seed 42. Both beat the plane reader most often when the object sits close to its category's typical box center, and least often when it sits far from it.

\begin{table}[H]
\centering
\caption{\textbf{Where the MLP-only reader beats the plane reader.} Head-to-head comparison at seed 42 on all 2,514 test scenes. Within each category, scenes are split into thirds by the distance between the annotated box center and the center of the class-prior box, in normalized field units. A reader beats the planes on a scene when its 3D IoU is higher than that of the separate ResNet-50. The class prior uses only the category, so its column shows how often a typical box is already enough.}
\label{tab:mlp_wins_by_placement}
\small
\setlength{\tabcolsep}{5pt}
\begin{tabular}{@{}lrrrr@{}}
\toprule
 & & Median & \multicolumn{2}{c}{Beats the planes (\%)} \\
\cmidrule(lr){4-5}
Scenes by distance from the typical center & Scenes & distance & DWSNet & Class prior \\
\midrule
Closest third & 841 & 0.060 & 32.3 & 21.3 \\
Middle third & 837 & 0.108 & 23.5 & 13.1 \\
Farthest third & 836 & 0.183 & 13.4 & 4.5 \\
\midrule
All test scenes & 2,514 & 0.107 & 23.1 & 13.0 \\
\bottomrule
\end{tabular}
\end{table}

\clearpage
\subsection{Sample Prediction Visualization}

\begin{figure}[H]
\centering
\includegraphics[height=.572\linewidth,trim=0 0 324.24bp 0,clip]{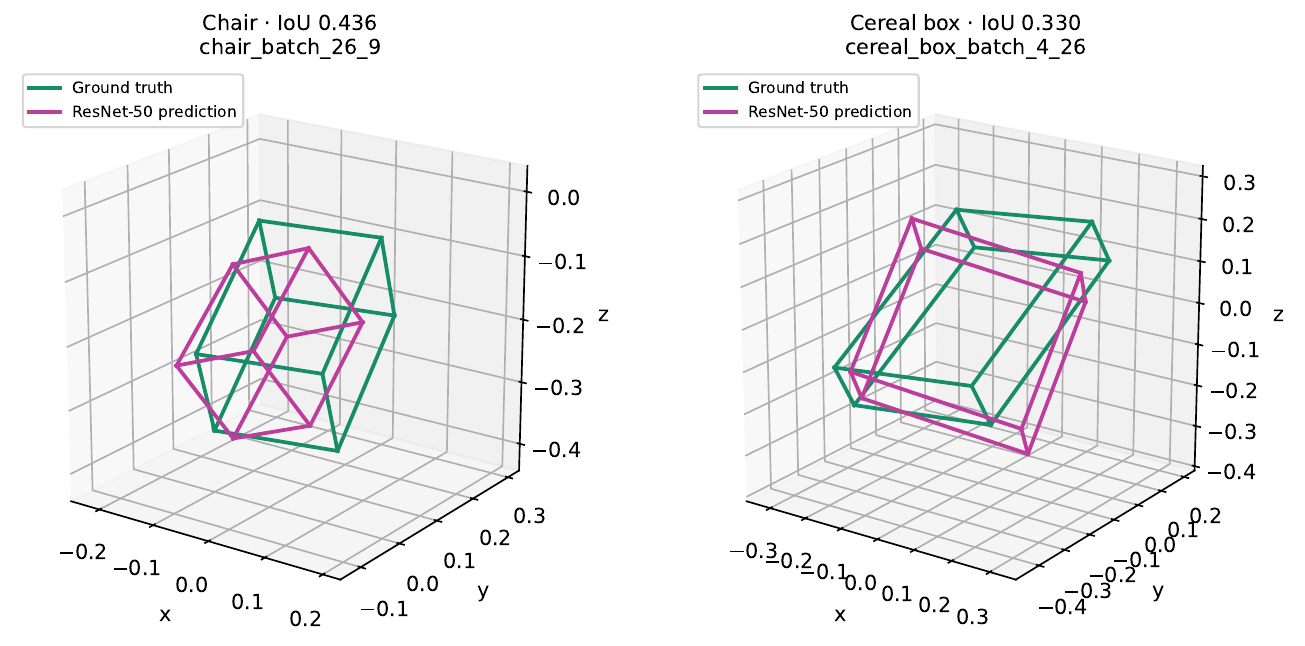}\par
\medskip
\includegraphics[height=.572\linewidth,trim=324.24bp 0 0 0,clip]{sec/figs/sample_prediction.pdf}
\caption{\textbf{Test-set cuboid predictions.} Plane-only ResNet-50 with separate backbones, ImageNet initialization, seed 42, and the supplied class. Green denotes the target and magenta the prediction in normalized field coordinates. For each of chair and cereal box, the displayed scene is nearest the class median IoU among the 2,514 test scenes, with scene ID breaking ties. These scenes are selected by this fixed rule rather than for unusually accurate fits.}
\label{fig:sample_prediction}
\end{figure}

Figure~\ref{fig:sample_prediction} shows a prediction near the median IoU for each of two categories.

\end{document}